%% file: main.tex
\pdfoutput=1
\documentclass{article}
\usepackage{iclr2027_conference,times}
\usepackage{amsmath,amssymb,amsthm,mathtools}
\usepackage{booktabs,graphicx,microtype,wrapfig,needspace,array}
\usepackage{float}
\usepackage{etoolbox}
\AtBeginEnvironment{table}{\setlength{\belowcaptionskip}{4pt}}
\AtBeginEnvironment{table*}{\setlength{\belowcaptionskip}{4pt}}
\floatstyle{ruled}
\newfloat{algorithm}{tbp}{loa}
\floatname{algorithm}{Algorithm}
\newcounter{algline}
\newenvironment{algorithmic}[1][]{\small\begin{list}{\arabic{algline}:}{%
 \usecounter{algline}\setlength{\leftmargin}{1.7em}\setlength{\labelsep}{0.5em}%
 \setlength{\itemsep}{1pt}\setlength{\parsep}{0pt}\setlength{\topsep}{3pt}}}{\end{list}}
\newcommand{\State}{\item}
\newcommand{\Require}{\item[]\textbf{Input:} }
\newcommand{\For}[1]{\item\textbf{for} #1 \textbf{do}}
\newcommand{\EndFor}{\item\textbf{end for}}
\usepackage{xcolor}
\usepackage[most]{tcolorbox}
\usepackage{hyperref}
\usepackage{url}
\usepackage{tabularx}

\definecolor{SFEditviolet}{HTML}{9375CD}
\definecolor{SFEditpale}{HTML}{E0C6E4}
\definecolor{SFEditink}{HTML}{654693}
\newcommand{\vio}[1]{{\color{SFEditink}#1}}
\definecolor{QAMgreen}{HTML}{1B6B3A}
\newcommand{\qamline}[1]{{\unskip\nobreak\hfil\penalty50\hskip1em\hbox{}\nobreak\hfil
 \hbox{\color{QAMgreen}$\triangleright$\,QAM: #1}\parfillskip=0pt\finalhyphendemerits=0\endgraf}}
\newcommand{\SFEditqam}{SFEdit(QAM)}
\newcommand{\E}{\mathbb{E}}
\newcommand{\R}{\mathbb{R}}
\newcommand{\A}{\mathcal{A}}
\newcommand{\D}{\mathcal{D}}
\newcommand{\KL}{\operatorname{KL}}
\newcommand{\pref}{\pi_{\mathrm{ref}}}
\newcommand{\vref}{v_{\mathrm{ref}}}
\newcommand{\env}{U_\kappa}
\newcommand{\prox}{T_\kappa}
\newcommand{\aprox}{\widehat T_\kappa}
\newcommand{\Lfm}{\mathcal{L}_{\mathrm{FM}}}
\newcommand{\Lam}{\mathcal{L}_{\mathrm{AM}}}
\newcommand{\Ltd}{\mathcal{L}_{\mathrm{TD}}}
\newtheorem{theorem}{Theorem}
\newtheorem{lemma}[theorem]{Lemma}
\newtheorem{proposition}[theorem]{Proposition}

\theoremstyle{remark}

\newtcolorbox{theorybox}{enhanced,sharp corners,
 colback=SFEditpale!17!white,colframe=SFEditviolet,boxrule=0pt,
 borderline west={2.5pt}{0pt}{SFEditviolet},left=8pt,right=8pt,
 top=1pt,bottom=1pt,before skip=7pt,after skip=7pt}
\hypersetup{colorlinks=true,linkcolor=SFEditink,citecolor=SFEditink,urlcolor=SFEditink,
 pdftitle={Flow Policy Optimization with Steerable Editing},pdfauthor={Wenkai Guo, Ziwei Wang}}

\title{Flow Policy Optimization with\\Steerable Editing}
\author{Wenkai Guo \& Ziwei Wang\thanks{Corresponding author.}\\
Nanyang Technological University\\
\texttt{\{wenkai.guo,ziwei.wang\}@ntu.edu.sg}\quad }
\iclrfinalcopy

\begin{document}
\raggedbottom
\maketitle

\begin{abstract}
Flow policies model multimodal actions and scale to generalist robot control, but optimizing them with online reinforcement learning remains costly in both interaction data and multi-step generation.
Prior methods tilt the flow toward high-value actions or edit its samples, yet an action with low current value is still worth generating if an edit moves it into a high-value region.
We introduce \emph{Steerable Flow Editing} (SFEdit), which accounts for this by deriving both the tilt and the edit from a single proximal policy-improvement objective.
A Wasserstein-smoothed KL regularizer yields an exact \emph{tilt--transport} factorization: the flow favors actions by the value attainable after correction, net of the movement cost, and a proximal map performs the correction.
The scaled proximal displacement provides the actor learning signal, and the same map determines the actions used for interaction and critic backups.
We realize the resulting tilt through adjoint matching and introduce iQAM, an integrating-factor discretization that reduces the degradation of few-step learning without additional vector--Jacobian products.
On 50 OGBench tasks across ten domains, SFEdit sets the state of the art with the highest final aggregate success online and in offline-to-online training on seven domains.
On two fine-grained real-robot manipulation tasks, it nearly triples the success of a frozen $\pi_{0.5}$ policy within 45 minutes of online training. Project page: \url{https://wkguo.github.io/SFEdit}

\end{abstract}

\begin{figure}[H]
\centering
\vspace{-0.6em}
\includegraphics[width=0.86\linewidth]{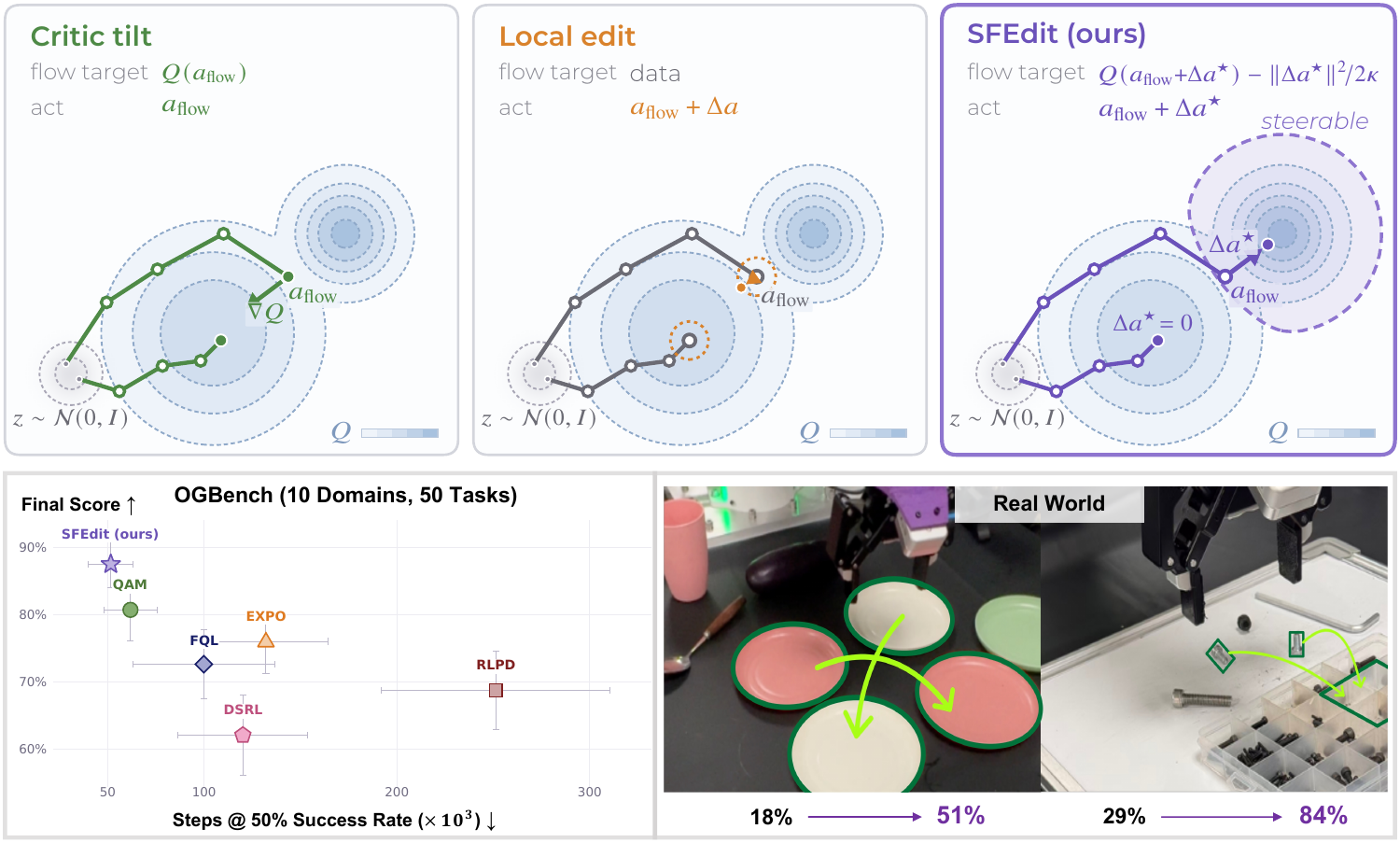}
\caption{\textbf{SFEdit edits an action only when the value it reaches pays for the move.} Top: the critic tilt pulls the flow sample $a$ into the broad mode of $Q$ (rings), and a local edit corrects $a$ within a fixed radius; SFEdit trains the flow on the proximal displacement and executes the edited action, which reaches higher from the steerable region (dashed).
Bottom: final OGBench success against steps to first reach 50\% success, and real-robot success of the frozen $\pi_{0.5}$ teacher (left) and SFEdit (right).}
\label{fig:teaser}
\end{figure}

\section{Introduction}
\label{sec:intro}

Flow policies generate actions by integrating a learned velocity field from noise, which lets them model multimodal behavior and scale to generalist robot control \citep{lipman2023flow,chi2023diffusionpolicy,black2025pi0}.
However, imitation-based learning bounds a policy by the quality and coverage of its data.
Online reinforcement learning (RL) can improve the policy directly through interaction: when an improved action is executed, its outcome corrects the critic where the improvement was made, whereas offline an action that leaves the data is scored only by the critic's extrapolation.
For a flow policy, this improvement also requires turning a critic's evaluation of individual actions into an update of the process that generated them.

Policy-gradient methods fine-tune flows through the generation process but rely on fresh on-policy rollouts \citep{ren2025dppo,zhang2025reinflow}; two mechanisms instead let flow policies learn online from off-policy data (Figure~\ref{fig:teaser}).
\emph{Tilting} trains the flow so that its samples favor actions the critic values, for example by regressing the velocity field onto critic-derived targets with adjoint matching or tilt matching \citep{domingo2025adjoint,potaptchik2026tilt}.
Q-learning with adjoint matching (QAM; \citealp{li2026qam}) trains flow policies in this way and is the current state of the art for optimizing flow policies with RL.
\emph{Editing} corrects each sample before execution, with a learned editor or a few steps of critic ascent \citep{dong2026expo,sobolmark2024parl,xu2026rltoken}, and leaves the flow itself unchanged.
Tilting reallocates probability among actions that the reference can produce, whereas editing moves individual actions under the constraints of the learned value and the predefined action space.
However, suppose that the critic has a broad region of moderate value and a narrow peak of high value.
An action just outside the peak has low value, so the tilt suppresses it, yet an edit would carry it onto the peak.
Once samples are edited, an action is worth generating for the value it reaches after the edit, but the critic tilt trains the flow as if its samples were final.
We therefore ask: \emph{what should a flow learn when its actions will be edited?}

We answer with a single objective.
Policy improvement is posed jointly over the law the flow generates and the law that is executed, with a KL penalty toward a reference and a quadratic cost on the movement between the two.
For a fixed critic, the optimizer factorizes exactly (Theorem~\ref{thm:factorization}).
The flow should learn the reference tilted by the \emph{upper Moreau envelope} of the critic, which scores an action by the best value reachable from it after paying the movement cost, and the executed policy is the image of this tilt under the associated \emph{proximal map}.
Tilting by the unedited critic leaves a gap in this objective even under the best editor, and the gap vanishes exactly when all samples gain equally from editing (Proposition~\ref{prop:sequential}).

We develop \emph{Steerable Flow Editing} (SFEdit) around this factorization.
Its practicality rests on one identity: the proximal displacement, divided by the movement scale, is the gradient of the envelope (Section~\ref{sec:targets}).
Editing an action and computing its learning signal are therefore the same computation, and one proximal operator supplies the actor's learning signal, the executed action, and the action at which the critic bootstraps.
We learn the tilt with adjoint matching, the basis of QAM, whose loss has the target tilt as its unique critical point \citep{domingo2025adjoint} and which requires neither policy likelihoods nor backpropagation through sampling, and add iQAM, an integrating-factor discretization of the adjoint recursion that stabilizes few-step adjoint learning without additional vector--Jacobian products (VJPs).

Our contributions are:
\begin{itemize}
\item a variational account and analysis of the flow improvement problem: the exact tilt--transport solution of proximal policy improvement, which applies to any learner of an exponential tilt, and the gap of tilting by the unedited critic;
\item SFEdit, an algorithm for the online improvement of pretrained flow policies, in which one proximal operator provides the learning signal, the executed action, and the bootstrap action, together with iQAM for few-step adjoint learning;
\item an evaluation on 50 OGBench tasks against 10 baselines with matched ablations of the target, the transport, and the discretization, a full offline-to-online comparison, and online adaptation of a frozen $\pi_{0.5}$ policy on two fine-grained real-robot tasks.
\end{itemize}

\section{Related Work}
\label{sec:related}

\paragraph{RL for generative policies.}
Diffusion and flow policies capture multimodal behavior and scale from visuomotor imitation to generalist robot control \citep{chi2023diffusionpolicy,black2025pi0,black2025pi05}.
RL improves them through value-guided training and distillation \citep{wang2023diffusionql,park2025fql}, policy gradients through the generation process \citep{ren2025dppo,zhang2025reinflow,mcallister2026fpo}, regression onto critic-derived targets \citep{psenka2024qsm,li2026qam}, or by steering a fixed prior through its latent noise or by re-ranking its samples \citep{wagenmaker2025dsrl,im2026lps,nakamoto2024vgps}.
Action chunking \citep{li2025chunking}, few-step generation \citep{frans2025shortcut,geng2025meanflow,zhan2026mvp}, and compact interfaces to large models \citep{xu2026rltoken} make such adaptation efficient.
SFEdit belongs to the regression family but changes the target: the flow is tilted by the value its samples reach after correction.

\paragraph{Tilting and editing samples.}
Stochastic optimal control turns reward-tilted sampling into regression problems for diffusion and flow models \citep{domingo2024socm,domingo2025adjoint,havens2025sampling,domingo2026smp,domingo2026unified}; related methods learn tilts without reward gradients \citep{potaptchik2026tilt} or bound online updates by path-space trust regions \citep{dong2026trqam}.
A complementary line improves actions after they are generated, through learned bounded editors \citep{dong2026expo,li2026qam}, critic ascent on sampled or replayed actions followed by distillation into the policy \citep{yang2023dipo,sobolmark2024parl}, or value-gradient guidance of a fixed generator \citep{xu2026vgf,zhou2026qgf}.
These methods differ from SFEdit in what the generator learns: it imitates data or improved actions, follows the unedited critic tilt, or stays fixed.
The idea of training a model for the value it attains after an inference-time procedure also underlies meta-learning \citep{finn2017maml,zhou2019efficient} and inference-aware alignment of language models under best-of-$N$ sampling \citep{chow2025inference,balashankar2025infalign}; for a cost-penalized continuous edit, it takes the closed form of an envelope tilt.

\paragraph{Wasserstein geometry in policy optimization.}
Relative entropy controls how probability is reallocated in policy improvement \citep{peters2010reps,abdolmaleki2018mpo}, whereas Wasserstein penalties charge for moving actions \citep{terpin2022trust,pfau2025wpo}; Wasserstein--Fisher--Rao geometry combines the two motions \citep{chizat2018interpolating,liero2018optimal}.
The infimal convolution of the two penalties is the Moreau--Yosida regularization of the KL divergence in Wasserstein space, a proximal optimal-transport divergence \citep{moreau1965proximite,jordan1998jko,ambrosio2008gradient,baptista2026proximal}, and Theorem~\ref{thm:factorization} relates to its dual representation.
Variants of QAM already refine the samples of a KL-regularized tilt under a Wasserstein or $\ell_\infty$ bound, but take the intermediate law to be the ordinary critic tilt \citep{li2026qam}.
We solve the joint problem exactly, identify its two factors with a flow learner and an action editor, and quantify the gap left by the ordinary tilt.

\section{Preliminaries}
\label{sec:prelim}

\paragraph{Online reinforcement learning.}
We consider a discounted MDP $(\mathcal S,\A,P,r,\gamma,\rho_0)$ with continuous actions $a\in\A\subset\R^d$, possibly chunks of primitive commands \citep{zhao2023act}, and seek a policy that maximizes the expected discounted return.
An off-policy actor--critic learns an action-value function $Q_\phi$ from replay transitions $(s,a,r,s',m)\sim\D$ with the temporal-difference loss on a detached target
\begin{equation}
 \Ltd(\phi)=\E_{\D,\,a'\sim\pi(\cdot\mid s')}
 \big[Q_\phi(s,a)-r-m\gamma\bar Q(s',a')\big]^2,
 \label{eq:td}
\end{equation}
where $m$ is the bootstrap mask and $\bar Q$ a target critic; Appendix~\ref{app:implementation} covers action chunks.

\paragraph{Conditional flow policies.}
A state-conditioned velocity field transports $x_0\sim\mathcal N(0,I)$ to an action along $\dot x_t=v_\theta(x_t,t\mid s)$, $t\in[0,1]$, with endpoint law $\pi_\theta(\cdot\mid s)$.
For the linear interpolation $x_t=(1-t)x_0+ta$, flow matching minimizes
\begin{equation}
 \Lfm(\theta)=\E_{(s,a)\sim\D,\,x_0,\,t}
 \big\|v_\theta(x_t,t\mid s)-(a-x_0)\big\|^2.
 \label{eq:fm}
\end{equation}
A reference field $\vref$ with endpoint law $\pref$ is fixed within each improvement step.
Action normalization and clipping are treated in Appendix~\ref{app:coordinates}.

\paragraph{Adjoint matching for tilted flows.}
For a differentiable bounded utility $f$, the problem $\max_\mu\{\E_\mu f-\KL(\mu\|\pref)\}$ has solution $d\mu\propto e^f d\pref$.
Adjoint matching learns this tilt by regression on detached trajectories \citep{domingo2025adjoint}.
For the linear interpolation, the memoryless stochastic representation uses
\begin{equation}
 b_{\mathrm{ref}}(x,t)=2\vref(x,t\mid s)-\frac{x}{t},\qquad
 \dot\lambda_t=-\nabla_x b_{\mathrm{ref}}(x_t,t)^\top\lambda_t,
 \qquad \lambda_1=-\nabla f(x_1),
 \label{eq:adjoint}
\end{equation}
with noise $\sigma_t=\sqrt{2(1-t)/t}$ for $0<t<1$.
Training paths follow the current controlled field, backward Jacobians use the reference, and the regression loss is
\begin{equation}
 \Lam(\theta)=\E\!\int_0^1
 \left\|\frac{2\big(v_\theta(x_t,t\mid s)-\vref(x_t,t\mid s)\big)}{\sigma_t}
       +\sigma_t\lambda_t\right\|^2dt.
 \label{eq:am}
\end{equation}
Paths, adjoints, and reference values are detached.
QAM uses $f=\beta Q$ with $\beta>0$ \citep{li2026qam}; Appendix~\ref{app:adjoint} gives the continuous-time interpretation and endpoint conventions.

\section{Steerable Flow Editing}
\label{sec:method}

SFEdit trains a flow to anticipate the correction applied to its actions.
We first derive the target distribution, then show that its learning signal also determines the executed and bootstrapped actions, and finally give the algorithm and contrast it with prior methods.

\subsection{Proximal policy improvement}
\label{sec:objective}
Fix a state, which we suppress from the notation, together with a reference law $\pref$ and a continuous critic $Q$ on a nonempty compact convex action set $\A$.
We jointly optimize the intermediate law $\mu$ learned by the flow and the executed action law $\pi$:
\begin{equation}
 \max_{\mu,\pi}\left\{
 \beta\E_\pi Q-\KL(\mu\|\pref)-\frac{W_2^2(\mu,\pi)}{2\kappa}\right\},
 \qquad \beta,\kappa>0.
 \label{eq:joint}
\end{equation}
The KL term controls how probability is reallocated, and the Wasserstein term charges for moving actions.
Adjoint matching trains the flow to reallocate probability, a tempering step in the Fisher--Rao geometry \citep{chopin2024tempering}, and the correction moves each sample, an optimal-transport trust-region step at a fixed multiplier \citep{terpin2022trust}.
QAM poses the same pair as constraints for its variants that refine samples, such as QAM-E: a KL constraint on an intermediate policy, approximated by the flow trained toward the critic tilt, and a Wasserstein constraint between that policy and the executed one \citep{li2026qam}.
Problem~\eqref{eq:joint} is the penalty form of the $W_2$ case.
Appendix~\ref{app:sequential} works out the other pairings and compares reweighting alone and moving alone with their combination (Figure~\ref{fig:frontier}).
Eliminating $\mu$ gives a Wasserstein-smoothed KL regularizer that permits finite-cost movement beyond the reference support (\citealp{baptista2026proximal}; Appendix~\ref{app:regularizer}).
For an anchor $a$, that is, an action proposed by the flow, define
\begin{equation}
 \env(a)=\max_{b\in\A}\left\{\beta Q(b)-\frac{\|b-a\|^2}{2\kappa}\right\},
 \label{eq:prox}
\end{equation}
and let $\prox(a)$ be a maximizing action.
The upper Moreau envelope $\env$ scores the best penalized correction, and the proximal map $\prox$ returns its endpoint \citep{moreau1965proximite,rockafellar1998variational}.
With these two objects, problem~\eqref{eq:joint} is solved in closed form, as stated below.

\begin{theorybox}
\begin{theorem}[Tilt--transport factorization]
\label{thm:factorization}
For any measurable selection $\prox$ of maximizers in~\eqref{eq:prox}, an optimizer of~\eqref{eq:joint} is
\begin{equation}
 \underbrace{d\mu^+(a)=Z^{-1}e^{\env(a)}d\pref(a)}_{\text{envelope tilt}},
 \qquad
 \underbrace{\pi^+=(\prox)_\#\mu^+}_{\text{proximal transport}},
 \quad Z=\E_{\pref}e^{\env}.
 \label{eq:factorization}
\end{equation}
The optimal value is $\log Z$, and the intermediate law $\mu^+$ is unique.
\end{theorem}
\end{theorybox}

Here $T_\#\mu$ is the law of $T(a)$ for $a\sim\mu$.
Intuitively, the envelope tilt allocates probability according to what the subsequent correction can achieve, and the proximal transport then carries out that correction.
The proof optimizes transported endpoints pointwise, leaving a Gibbs variational problem over anchors (Appendix~\ref{app:factorization}).
The movement scale interpolates between tilting and editing: as $\kappa\to0$, $\env\to\beta Q$ uniformly and $\prox$ tends to the identity, which recovers the ordinary critic tilt; as $\kappa\to\infty$, $\mu^+\to\pref$ and every limit point of $\prox(a)$ maximizes $Q$, so reference samples are moved greedily to critic maxima (Appendix~\ref{app:limits}).

The factorization also quantifies what is lost when the tilt and the edit are designed in sequence.
QAM-E trains the flow toward the critic tilt, as if its samples were executed directly, and an editor then moves them \citep{li2026qam}.
Even with the best editor for these samples, the proximal map, the resulting pair of laws is in general suboptimal for~\eqref{eq:joint}, by the amount given below (proof in Appendix~\ref{app:sequential}).

\begin{theorybox}
\begin{proposition}[Gap of the unedited tilt]
\label{prop:sequential}
Let $d\mu_Q\propto e^{\beta Q}d\pref$ and $\Delta=\env-\beta Q\ge0$.
The pair $(\mu_Q,(\prox)_\#\mu_Q)$ falls short of the optimum in~\eqref{eq:joint} by
\begin{equation}
 \KL(\mu_Q\|\mu^+)=\log\E_{\mu_Q}e^\Delta-\E_{\mu_Q}\Delta\ge0,
 \label{eq:sequentialgap}
\end{equation}
with equality exactly when $\Delta$ is constant $\mu_Q$-almost surely.
\end{proposition}
\end{theorybox}

The correction gain $\Delta(a)$ is large where the critic rises steeply from the anchor, so the envelope tilt favors such anchors.
The gap is positive whenever anchors differ in this gain (Figure~\ref{fig:toy}).
Since it compares target laws, the result holds for any learner of the critic tilt.

\subsection{One operator for learning, acting, and bootstrapping}
\label{sec:targets}
Adjoint matching learns a tilt from the gradient of its utility, the terminal condition of~\eqref{eq:adjoint}, and here the utility is $\env$.
The transport supplies this gradient.
With~\eqref{eq:prox} extended to anchors in $\R^d$, Danskin's theorem \citep{danskin1966maxmin} makes $\env$ differentiable wherever the maximizing endpoint is unique, with gradient (Lemma~\ref{lem:gradient}, Appendix~\ref{app:gradient})
\begin{equation}
 \nabla\env(a)=\frac{\prox(a)-a}{\kappa}.
 \label{eq:gradient}
\end{equation}
One proximal solve at an anchor therefore returns both the corrected action and the learning signal, and SFEdit uses the operator at three sites.
For actor learning, substituting $f=\env$ in~\eqref{eq:adjoint} gives the terminal signal $\lambda_1=-(\prox(x_1)-x_1)/\kappa$, where QAM uses $-\beta\nabla Q(x_1)$.
For interaction, the policy executes $\prox(a)$ for $a\sim\pi_\theta$ and stores it in replay.
For bootstrapping, the same map is applied to the next-state sample in~\eqref{eq:td}, so the critic evaluates the executed policy.
Under a fixed critic, the exact update of Theorem~\ref{thm:factorization} is also a policy improvement step (proof in Appendix~\ref{app:improvement}).

\begin{theorybox}
\begin{proposition}[Fixed-critic improvement]
\label{prop:improvement}
The optimizer in Theorem~\ref{thm:factorization} satisfies
\begin{equation}
 \E_{\pi^+}Q-\E_{\pref}Q\ge
 \frac{\KL(\mu^+\|\pref)}{\beta}
 +\frac{\E_{a\sim\mu^+}\|\prox(a)-a\|^2}{2\kappa\beta}.
 \label{eq:improvement}
\end{equation}
If $Q$ is continuously differentiable near $\A$ and $\|\nabla Q\|\le G$ on $\A$, then $\|\prox(a)-a\|\le\kappa\beta G$ for every $a\in\A$.
\end{proposition}
\end{theorybox}

The gain in critic value is at least $1/\beta$ times the regularization paid: the KL cost of reallocating probability plus the cost of moving actions.
Both terms are nonnegative, so $\pi^+$ has at least the critic value of the reference.
The second statement bounds every edit by $\kappa\beta G$.
Both statements concern an exact update under a fixed critic and do not bound the online return, which Section~\ref{sec:experiments} assesses.
Appendix~\ref{app:approximation} analyzes approximate actor fitting, numerical sampling, and finite proximal solves.

\subsection{Practical algorithm}
\label{sec:practical}
For box-bounded actions, we approximate $\prox$ by projected gradient ascent on the objective in~\eqref{eq:prox}, with gradient $\beta\nabla Q(b)-(b-a)/\kappa$ and step size $\rho\kappa$, which is the relaxed fixed-point iteration
\begin{equation}
 y_0=a,\qquad
 y_{j+1}=\operatorname{clip}\big(y_j+\rho\,(a+\kappa\beta\nabla Q(y_j)-y_j),\,a_{\min},a_{\max}\big),
 \qquad \aprox(a)=y_M,
 \label{eq:solver}
\end{equation}
with the anchor $a$ fixed and $\rho=1/2$.
Its fixed points are exactly the stationary points of~\eqref{eq:prox}, and it converges to the unique maximizer with factor $1-\rho(1-\kappa\beta L)$ if $\nabla Q$ is $L$-Lipschitz and $\kappa\beta L<1$.
Outside this regime, a converged solve is guaranteed only to be a stationary point (Appendix~\ref{app:approximation}).
We use $M=4$ iterations by default; Appendix~\ref{app:oneiteration} treats a single iteration, and Appendix~\ref{app:solversteps} varies $M$.

Algorithm~\ref{alg:SFEdit} applies $\aprox$ at the three sites (lines~\ref{line:exec}, \ref{line:td}, and~\ref{line:seed}), with the reference and target critics held fixed while targets are built and with proximal iterates detached.
In simulation we follow QAM: flow matching~\eqref{eq:fm} on replay trains a behavior field whose Polyak average is the reference $\vref$, and $\Lam$, with weight $c_{\mathrm{AM}}=1$, trains the actor $v_\theta$ (Appendix~\ref{app:fields}; robot: Appendix~\ref{app:realprotocol}).

Line~\ref{line:iqam}, the fourth marked line, is \emph{iQAM}, our integrating-factor discretization of the backward recursion for $\lambda$.
On the time grid $0=t_0<\cdots<t_K=1$, let $h_i=t_{i+1}-t_i$ and $d_i=t_i/t_{i+1}$.
By~\eqref{eq:adjoint}, the adjoint obeys $\dot\lambda=-2(\nabla_x\vref)^\top\lambda+\lambda/t$ along the path, and QAM integrates it by the Euler step $\lambda_i=d_i\lambda_{i+1}+2h_iJ_i^{\top}\lambda_{i+1}$, whose Jacobian $J_i=\nabla_x\vref(x_i,t_{i+1}\mid s)$ is taken at the state $x_i$.
iQAM removes the scalar term by the substitution $\lambda=tz$ and takes the Euler step in $z$, which multiplies the Jacobian increment by $d_i$ as well.
The factor is set by the dynamics and reduces the degradation of few-step learning (Figure~\ref{fig:ablations}; derivation and norm bound in Appendix~\ref{app:iqam}).
In our computational tests, an SFEdit update takes 1--8\% longer than a QAM update (Appendix~\ref{app:compute}), and SFEdit, unlike earlier edit-based methods, adds no network.
Appendix~\ref{app:implementation} lists all settings.

\begin{algorithm}[t]
\caption{\textbf{SFEdit.} Violet marks the envelope targets, transport, and iQAM factor; each green comment gives QAM's version of the line, and $h_i$, $d_i$, and $J_i$ are defined in Section~\ref{sec:practical}.}
\label{alg:SFEdit}
\begin{algorithmic}[1]
\Require Actor $v_\theta$, reference $\vref$, target critics, replay $\D$; $\beta$, \vio{$\kappa$}; steps $K$, \vio{$M$}
\State\label{line:exec} Sample $\tilde a\sim\pi_\theta(\cdot\mid s)$; execute \vio{$a=\aprox(s,\tilde a)$}; store $(s,a,r,s',m)$\qamline{$a=\tilde a$}
\State Sample a replay batch and $\tilde a'\sim\pi_\theta(\cdot\mid s')$
\State\label{line:td} Update critics by~\eqref{eq:td} with \vio{$a'=\aprox(s',\tilde a')$}\qamline{$a'=\tilde a'$}
\State Sample a detached $K$-step training path under the current controlled field
\State\label{line:seed} Set $\bar x_K=\operatorname{clip}(x_K)$ and \vio{$\lambda_K=-\big(\aprox(s,\bar x_K)-\bar x_K\big)/\kappa$}\qamline{$\lambda_K=-\beta\nabla Q(s,x_K)$}
\For{$i=K-1,\ldots,0$}
 \State\label{line:iqam} $g_i=J_i^\top\lambda_{i+1}$ (one VJP);\quad $\lambda_i=d_i\lambda_{i+1}+\vio{d_i}\,2h_ig_i$\qamline{$\lambda_i=d_i\lambda_{i+1}+2h_ig_i$}
\EndFor
\State Update the behavior field on $\Lfm$ and the actor on $c_{\mathrm{AM}}\Lam$; update target critics and reference
\end{algorithmic}
\end{algorithm}

\section{Experiments}
\label{sec:experiments}

We first examine the exact solution of~\eqref{eq:joint} in one dimension and then ask whether SFEdit improves flow policies through online interaction, which of its components account for the gains, how it fares in the full offline-to-online pipeline, and whether the gains carry over to fine-grained real-robot manipulation.
Throughout, \emph{SFEdit} uses iQAM; \emph{\SFEditqam{}} keeps the original adjoint discretization with the same envelope target and transport; and \emph{iQAM} changes only the discretization of QAM.

\begin{figure}[t]
\centering
\includegraphics[width=\linewidth]{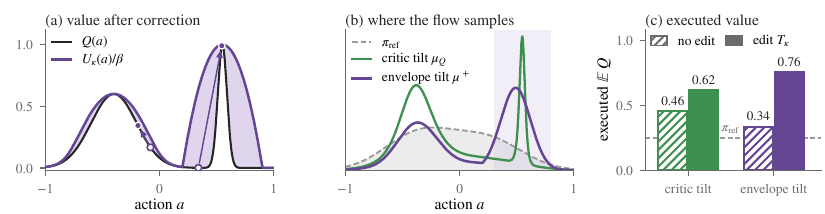}
\caption{\textbf{The flow should favor actions that the edit can improve} (exact solution of~\eqref{eq:joint} in one dimension).
Left: the envelope $\env/\beta$ lies above the critic by the correction gain (shaded); arrows show two edits, from a flow sample (open circle) to the edited action (filled dot).
Middle: compared with the critic tilt $\mu_Q$, the envelope tilt $\mu^+$ puts more mass near the narrow peak.
Right: expected value of the executed action, without and with the edit.}
\label{fig:toy}
\end{figure}

\paragraph{A one-dimensional example.}
Figure~\ref{fig:toy} solves~\eqref{eq:joint} exactly for a critic with a broad mode and a narrow, higher peak.
The critic tilt favors the broad mode, whereas the envelope tilt moves mass toward actions from which the edit reaches the peak.
With the edit, the envelope tilt reaches a higher executed value than the critic tilt; without the edit, it falls below the critic tilt (Appendix~\ref{app:sequential}).

\subsection{Experimental setup}
\label{sec:setup}

\paragraph{Protocol.}
We study the online phase of offline-to-online RL from a start shared by all methods.
In simulation, every method is initialized from the same per-task checkpoint of offline QAM, keeps the offline dataset in its replay buffer, and trains for 500k environment steps with one update per step.
The start is shared so that methods differ only in what they gain through interaction, and weak (at most 10\% success; Appendix~\ref{app:weakstarts}) so that every task has headroom.

\paragraph{Simulation.}
We evaluate 50 tasks, five in each of ten OGBench domains spanning maze navigation, sequential manipulation, and combinatorial rearrangement \citep{park2025ogbench}: antmaze (large, giant), humanoidmaze (medium, large), cube (double, triple, quadruple), puzzle ($3{\times}3$, $4{\times}4$), and scene.
We run five seeds per task and report aggregate success over the 50 tasks.
All tilt-based methods, including QAM and QAM-E, share the inverse temperature $\beta=3$ (Appendix~\ref{app:baselines}).
SFEdit uses $\kappa=0.02$ in nine domains and $0.2$ in antmaze-giant, and Appendix~\ref{app:protocol} specifies checkpoint selection, evaluation, and aggregation.

\begin{figure}[t]
\centering
\includegraphics[width=0.92\linewidth]{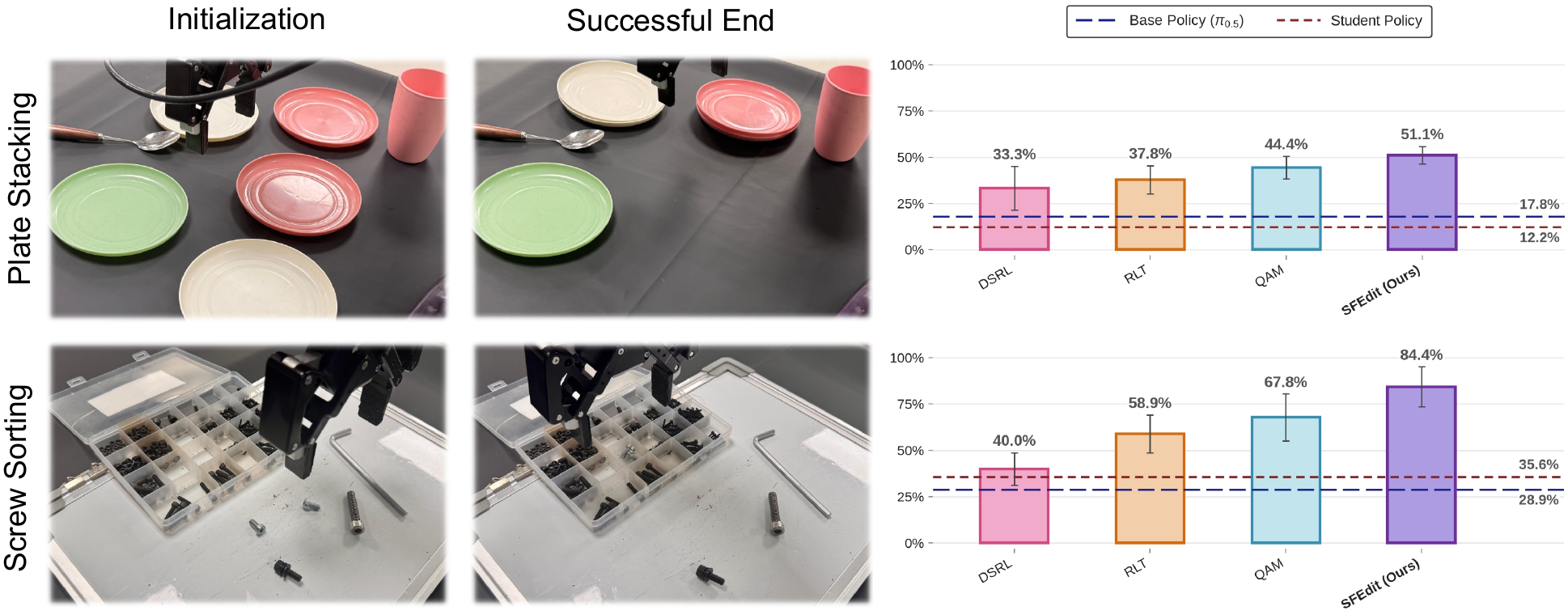}
\caption{\textbf{Real-robot tasks and success after online adaptation.} Left: initial and completed scenes.
Right: success after the 45-minute online training budget, averaged over three runs with 30 evaluation episodes each; error bars show the standard deviation over the three runs.
Dashed lines mark the frozen $\pi_{0.5}$ teacher (Base Policy) and the distilled student before RL.}
\label{fig:realresults}
\end{figure}

\paragraph{Real world.}
We use a Franka Research~3 arm with a wrist-mounted and an external camera and design two tasks that demand precise, multi-stage manipulation (Figure~\ref{fig:realresults}).
\emph{Screw Sorting} requires repeatedly picking screws of a target size among others and placing them into empty slots of a screw box.
\emph{Plate Stacking} requires stacking plates by color: the shallow plates must be grasped at accurate approach angles, and the next plate must be chosen among distractors, including cups, spoons, and plates of colors absent from the demonstrations.
Object positions are randomized, and an episode succeeds only if the task is completed within 200 control steps for Screw Sorting and 250 for Plate Stacking.
The teacher is $\pi_{0.5}$ \citep{black2025pi05} fine-tuned on 100 teleoperated demonstrations (60 for Screw Sorting and 40 for Plate Stacking); it stays frozen during online learning.
Each method receives three runs per task, each with a 45-minute online budget and no human interventions, and each final policy is evaluated on 30 episodes (Appendix~\ref{app:realprotocol}).

\paragraph{Student policy.}
For SFEdit and QAM, we distill from the teacher a compact flow with about $1/50$ of the parameters of its action expert, which keeps online updates cheap.
The student takes the teacher's frozen representation and proprioception as input, generates an action chunk with four Euler steps, and predicts the action rather than a residual.
Only the student and the critic are trained online.

\paragraph{Baselines.}
In simulation, we compare with \emph{RLPD}, a Gaussian actor--critic using prior data \citep{ball2023rlpd}; \emph{FQL}, which distills a flow into a one-step actor \citep{park2025fql}; \emph{IFQL}, the flow counterpart of implicit Q-learning policy extraction \citep{hansen2023idql,li2026qam}; \emph{DSRL}, which optimizes the sampler's latent noise \citep{wagenmaker2025dsrl}; \emph{EXPO}, which learns edits to an expressive base policy \citep{dong2026expo}; \emph{QSM}, which supervises denoising with critic gradients \citep{psenka2024qsm}; and \emph{QAM}, its basic-adjoint ablation \emph{BAM}, its edit variant \emph{QAM-E}, which adds a learned edit network to the critic tilt and trains it from the first online step, and its trust-region variant \emph{TRQAM} \citep{li2026qam,dong2026trqam}.
On the real robot, DSRL steers the frozen teacher through its initial noise; \emph{RLT} trains a compact actor--critic on the teacher's representation and reference action chunks \citep{xu2026rltoken}, which makes it an implicit EXPO-style method; and QAM uses the same student as SFEdit with the unedited critic tilt, the original adjoint discretization, and no transport.
Within each setting, all methods share data, evaluation, and online budget, while policy interfaces follow each method (Appendix~\ref{app:baselines}).

\subsection{Online learning in simulation}
\label{sec:simquestion}

\begin{figure}[t]
\centering
\includegraphics[width=\linewidth]{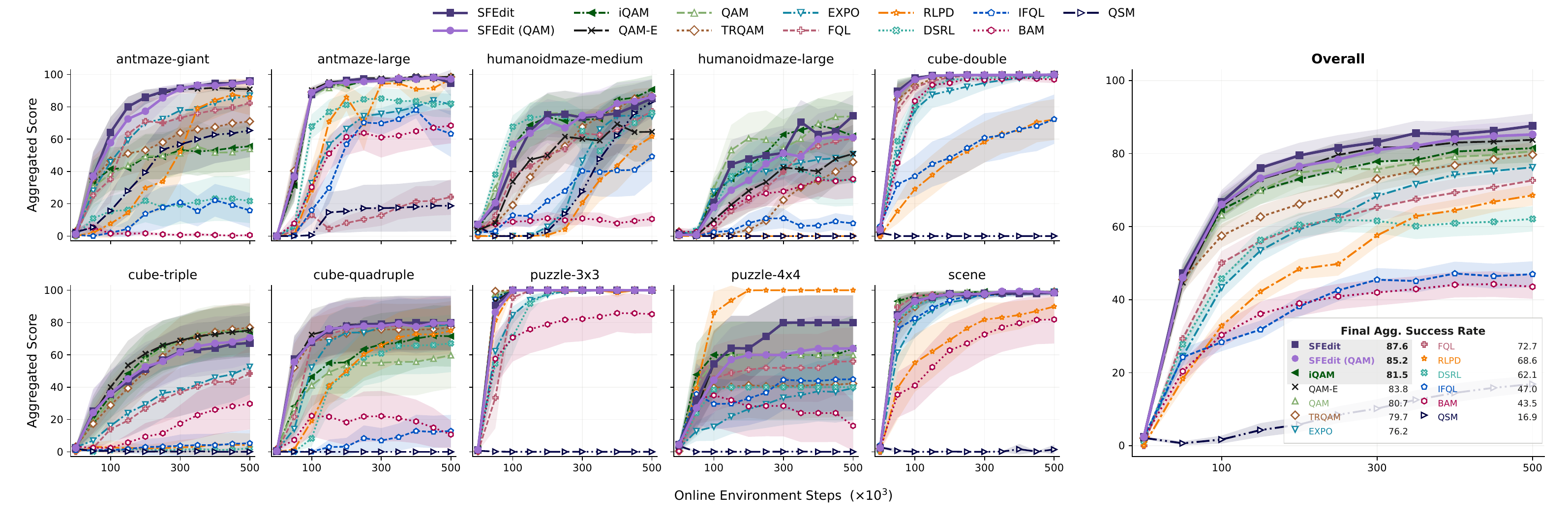}
\caption{\textbf{Online learning on ten OGBench domains (five tasks each, five seeds).} The rightmost panel averages the ten domains, and its legend lists the final aggregate success of each method.
SFEdit uses iQAM, while \SFEditqam{} retains the original adjoint update.
Shaded bands are 95\% intervals over the 25 runs (five tasks, five seeds) of a domain and, for the aggregate, the propagated domain standard errors.}
\label{fig:online}
\end{figure}

\begin{table}[t]
\centering\small
\setlength{\tabcolsep}{3pt}
\caption{\textbf{Offline-to-online training (seven domains).}
Success (\%) after 1M offline updates $\rightarrow$ after 500k online steps.
Top: results released with QAM \citep{li2026qam}.
Bottom: our code base, including our runs of QAM and QAM-E.
Bold: highest final success in each column.}
\label{tab:o2o}
\resizebox{\linewidth}{!}{%
\begin{tabular}{@{}lcccccccc@{}}
\toprule
 & am-giant & hm-med. & hm-large & cube-2 & cube-3 & cube-4 & puz-4 & Overall\\
\midrule
QAM (released)
 & $18\to53$ & $67\to83$ & $11\to21$
 & $64\to\mathbf{100}$ & $3\to70$ & $3\to71$
 & $0\to3$ & $23.8\to57.3$\\
QAM-E (released)
 & $1\to95$ & $59\to83$ & $2\to16$
 & $65\to\mathbf{100}$ & $5\to\mathbf{79}$ & $7\to79$
 & $39\to99$ & $25.3\to78.7$\\
\midrule
QAM
 & $5\to56$ & $66\to84$ & $2\to54$
 & $64\to\mathbf{100}$ & $5\to77$ & $14\to60$
 & $11\to73$ & $24.0\to71.9$\\
QAM-E
 & $1\to\mathbf{96}$ & $62\to85$ & $1\to29$
 & $65\to\mathbf{100}$ & $6\to68$ & $0\to79$
 & $35\to\mathbf{100}$ & $24.4\to79.7$\\
SFEdit
 & $0\to\mathbf{96}$ & $65\to\mathbf{90}$ & $1\to\mathbf{65}$
 & $41\to\mathbf{100}$ & $5\to74$ & $4\to\mathbf{80}$
 & $33\to\mathbf{100}$ & $21.3\to\mathbf{86.4}$\\
\bottomrule
\end{tabular}%
}
\end{table}

\begin{figure}[!t]
\centering
\includegraphics[width=0.96\linewidth]{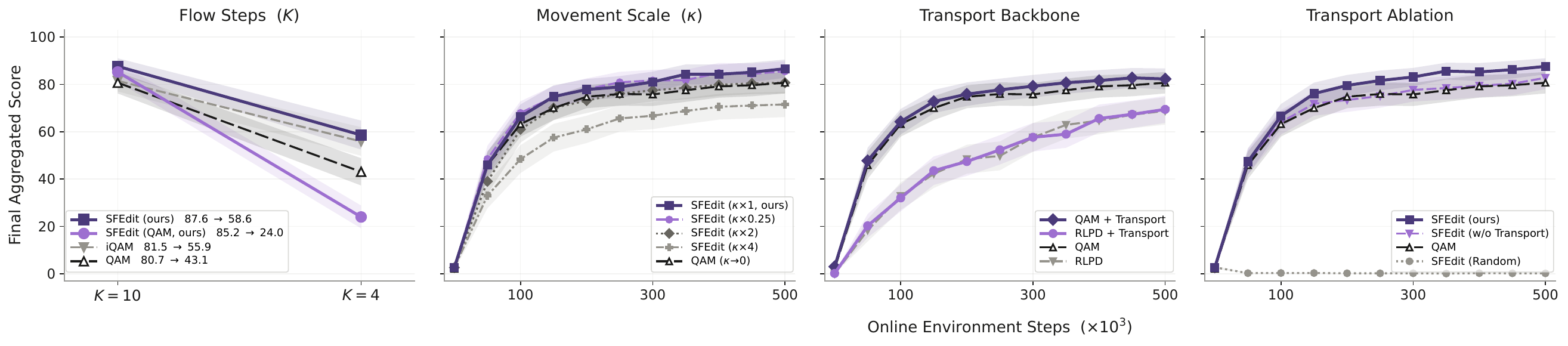}
\caption{\textbf{Ablations (ten domains).} From left: final aggregate success with ten or four flow steps; movement scale $\kappa$, with QAM for reference; transport added to QAM and RLPD; and transport removed or randomized in direction, both built on \SFEditqam{}, with SFEdit for reference.
Bands are $\pm1$ standard error across tasks.}
\label{fig:ablations}
\end{figure}

\paragraph{Online results.}
SFEdit reaches the highest final aggregate success, 87.6\% (Figure~\ref{fig:online} and Table~\ref{tab:domainscores}), and reaches 50\% success earliest (Figure~\ref{fig:teaser}).
Its lead over QAM is significant ($p=1.5\times10^{-4}$; Appendix~\ref{app:statistics}) and largest where QAM leaves the most headroom: in the three domains where QAM ends below 60\%, SFEdit gains 20 to 42 points (Appendix~\ref{app:diag}).
Most of the lead comes from the target and the transport: \SFEditqam{}, which keeps the adjoint update of QAM, already reaches 85.2\%.
QAM-E, which trains an additional edit network, reaches 83.8\% here and 84.7\% in the results released with QAM, so SFEdit outperforms a learned editor without training one.

\paragraph{Offline and offline-to-online results.}
Table~\ref{tab:o2o} reports the full pipeline in our code base, where QAM-E also trains its edit network offline, next to the results released with QAM \citep{li2026qam}.
Offline training leaves most tasks far from solved, and SFEdit ends with the lowest average success of the three methods (21.3\%, against 24.0\% for QAM and 24.4\% for QAM-E).
The online phase moves SFEdit from last to first: it finishes with the highest average success (86.4\%, against 71.9\% for QAM and 79.7\% for QAM-E), above the released QAM-E (78.7\%) as well, so its advantage is built through interaction and holds under both protocols (Appendix~\ref{app:o2o}).

\paragraph{Ablations.}
Figure~\ref{fig:ablations} separates the target, the transport, and the discretization.
QAM+transport edits the samples of the ordinary critic tilt with the same solver; replacing its critic target with the envelope target gives \SFEditqam{} and raises the aggregate from 82.3\% to 85.2\%, while removing the transport from \SFEditqam{} lowers it to 82.8\%: in aggregate each part helps, and the two help most together.
A random direction of the same magnitude collapses learning, so the transport acts through its direction.
Movement also needs a price: a quarter of the default movement scale performs about as well as the default (86.5\% against 87.6\%), and two and four times the default lower the aggregate to 80.7\% and 71.5\%, plausibly because large edits leave the region where the critic was trained.
With four instead of ten flow steps, the original adjoint recursion degrades sharply, and iQAM retains most of the performance at the same number of VJPs.

\paragraph{Solver iterations, edited actions, and critic error.}
Table~\ref{tab:analysis} varies three parts of the method.
A single solver step loses much of the gain in two of the four domains, and more steps help where the solver converges slowly (Appendix~\ref{app:solversteps}).
Editing both actions is necessary in antmaze-giant but not in antmaze-large, which is near the ceiling.
With an error at the scale of the gradient added to every critic gradient, including those of the edits, SFEdit loses at most 2 points while QAM loses 6 to 7 (Appendix~\ref{app:noise}).

\begin{table}[t]
\centering\small
\setlength{\tabcolsep}{4pt}
\caption{\textbf{Three variations of SFEdit (three seeds; defaults from Table~\ref{tab:domainscores}).} Final success (\%), five tasks per domain: (a)~proximal iterations $M$; (b)~transport on one action only; (c)~critic gradients perturbed by an error of their own size ($\sigma=1$). Abbreviations: am, antmaze; hm, humanoidmaze; cube-2/3/4, cube-double/triple/quadruple; puz-4, puzzle-$4{\times}4$.}
\label{tab:analysis}
\resizebox{\linewidth}{!}{%
\begin{tabular}[t]{@{}lcccc@{}}
\multicolumn{5}{@{}l}{(a) Proximal iterations}\\
\toprule
$M$ & am-giant & cube-3 & cube-4 & puz-4\\
\midrule
1 & 74.1 & 74.9 & 79.7 & 60.0\\
2 & 92.9 & 74.1 & 79.7 & 66.7\\
4 & 95.9 & 67.4 & 79.8 & 80.0\\
8 & 95.3 & 69.2 & 79.9 & 93.3\\
\bottomrule
\end{tabular}\hspace{1.2em}%
\begin{tabular}[t]{@{}lcc@{}}
\multicolumn{3}{@{}l}{(b) Edited action}\\
\toprule
 & am-giant & am-large\\
\midrule
QAM (no edit) & 53.9 & 97.4\\
executed only & 39.7 & 99.2\\
bootstrap only & 61.5 & 94.5\\
both (SFEdit) & 95.9 & 94.7\\
\bottomrule
\end{tabular}\hspace{1.2em}%
\begin{tabular}[t]{@{}lcc@{}}
\multicolumn{3}{@{}l}{(c) Critic-gradient error}\\
\toprule
 & am-giant & cube-4\\
\midrule
QAM & 53.9 & 59.8\\
QAM, $\sigma=1$ & 48.1 & 52.9\\
SFEdit & 95.9 & 79.8\\
SFEdit, $\sigma=1$ & 94.0 & 79.9\\
\bottomrule
\end{tabular}}
\end{table}

\subsection{Real-robot adaptation}
\label{sec:realquestion}

\paragraph{Results.}
On Screw Sorting, SFEdit raises success from 28.9\% for the frozen teacher to 84.4\% within 45 minutes of online training, against 67.8\% for QAM, 58.9\% for RLT, and 40.0\% for DSRL; the distilled student starts at 35.6\%, so the gain is made online (Figure~\ref{fig:realresults}).
On Plate Stacking, SFEdit raises success from 17.8\% to 51.1\%, again ahead of QAM (44.4\%), RLT (37.8\%), and DSRL (33.3\%).
The lead appears early: after 10 minutes on Screw Sorting, SFEdit reaches 54.4\% and QAM 44.4\% (Appendix~\ref{app:realprotocol}).
QAM shares the student and the critic, so the comparison measures SFEdit's full update, iQAM included; with three runs per method, the error bars of the two overlap on both tasks.

\begin{figure}[t]
\centering
\includegraphics[width=0.92\linewidth]{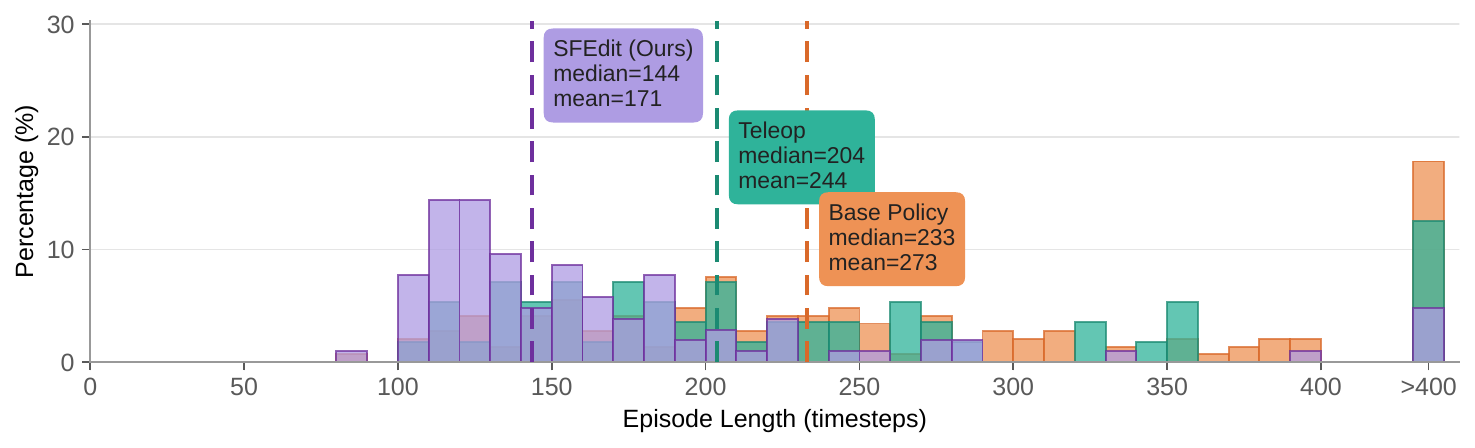}
\caption{\textbf{Episode lengths of successful Screw Sorting rollouts with the step limit lifted.} Medians (dashed): SFEdit 144 steps, teleoperation (Teleop) 204, frozen teacher (Base Policy) 233.
Each histogram is normalized within its method, and the last bin pools episodes longer than 400 steps.}
\label{fig:episode_length}
\end{figure}

\begin{figure}[t]
\centering
\includegraphics[width=0.86\linewidth]{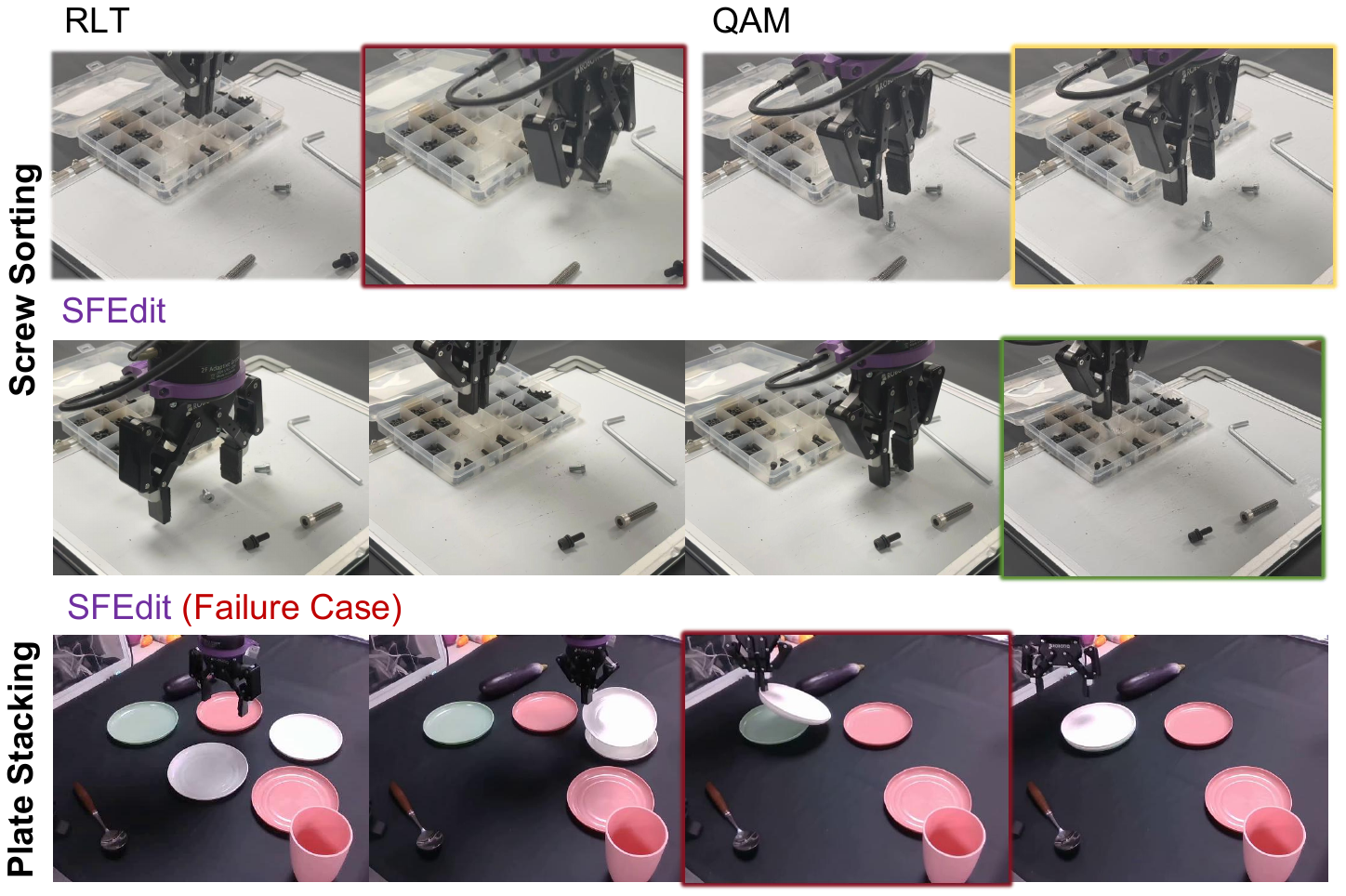}
\caption{\textbf{Representative rollouts.} Framed images mark the decisive moment.
Screw Sorting: RLT fails at the grasp (red), QAM hesitates (yellow), and SFEdit completes the grasp and placement (green).
Plate Stacking: an SFEdit failure, stacking onto a plate whose color was absent from the demonstrations.
The examples show where executions diverge, not how often.}
\label{fig:realcase}
\end{figure}

\noindent\textbf{Case study.}\quad
Because success is counted within a fixed step budget, part of these gains reflects faster completion.
With the step limit lifted, successful Screw Sorting episodes are about 38\% shorter with SFEdit than with the teacher and also shorter than teleoperation (Figure~\ref{fig:episode_length}).
In the representative rollouts of Figure~\ref{fig:realcase}, RLT fails to grasp at the height of the screw, and QAM hesitates, whereas SFEdit grasps the screw and aligns it with a free slot.
On Plate Stacking, the gain comes mainly from grasping the shallow plates at accurate approach angles, a precise correction of the kind the transport supplies.
The failure shown in the figure, a plate stacked on one whose color is absent from the demonstrations, is a selection error of the frozen representation, which lies outside what a motion edit can correct.
We exclude human interventions, which prior systems use to correct such errors \citep{luo2025hilserl}, so the results measure autonomous learning alone.

\section{Discussion}
\label{sec:discussion}
SFEdit treats generating an action and correcting it as one policy-improvement problem and solves it exactly: the flow learns to favor actions by the value they reach after a priced edit, and the executed policy applies that edit.
One proximal operator supplies the learning signal, the executed action, and the bootstrap action, so SFEdit adds no network to the backbone learning algorithm.
Across 50 simulated tasks and two real-robot manipulation tasks, this joint design improves flow policies, most where precise corrections decide success.

The analysis assumes a fixed critic and exact optimization, whereas learned critics, approximate actors, and finite solves only approximate them, so it does not guarantee monotonic improvement in return.
An upper envelope can also spread an overestimated value peak, which a pessimistic critic tempers only in part, and the movement penalty limits how far an action moves without making the executed action safe.
The transport pays off most where edits are large and can cost a few points where success is already near saturation. The frozen representation of the robot policy bounds adaptation in unseen scenes, where the flow may propose only candidates that an edit cannot rescue.
The principle of training a generator on the value its outputs reach after refinement applies wherever samples are corrected before use; because the edit needs no training, the update also extends to offline training and to larger robot policies, which we leave to future work.

\subsubsection*{Reproducibility statement}
Appendices~\ref{app:factorization}--\ref{app:adjoint} contain all proofs, and Figure~\ref{fig:toy} is an exact computation on a grid of 4{,}001 actions.
Appendices~\ref{app:implementation}--\ref{app:realprotocol} specify the implementation, baseline configurations, simulation protocol, ablation arms, and real-robot setup, with hyperparameters in Tables~\ref{tab:hparams}, \ref{tab:perdomain}, and~\ref{tab:realhparams}.
Code and configurations are available at \url{https://github.com/wkguo/SFEdit_sim} (simulation) and \url{https://github.com/wkguo/SFEdit_real} (real robot), and the OGBench datasets are public \citep{park2025ogbench}.

\subsubsection*{AI use statement}
We used large language models to polish text in all sections and to search for related work.
They assisted with the theory part by checking proofs in Appendices~\ref{app:factorization}--\ref{app:adjoint}, including the regularization-cost analysis of Appendix~\ref{app:sequential}, which they proposed during revision.
They also wrote the scripts for the one-dimensional example of Figures~\ref{fig:toy} and~\ref{fig:frontier}, whose results the authors analyzed.

The authors conceived the method, implemented it, designed and ran all simulation and real-robot experiments, and take full responsibility for the paper.

\subsubsection*{Acknowledgments}
This research is supported by the Ministry of Education, Singapore, under its Academic Research Fund (AcRF) Tier~2 (MOE-T2EP50125-0004) and AcRF Tier~1 Seed Project (RS17/24), and by the Singapore National Robotics Programme under Research Projects DS-RFM (M25N4N2009) and DEM (M25N4N2150).

\clearpage
\input{appendix}
\end{document}

%% file: appendix.tex
\appendix
\section{The tilt--transport factorization}
\label{app:factorization}

This appendix treats one state and one fixed critic.
Let $\A\subset\R^d$ be nonempty and compact, $\pref\in\mathcal P(\A)$, and $Q:\A\to\R$ continuous.
Write
\begin{equation}
 g(a,b)=\beta Q(b)-\frac{\|b-a\|^2}{2\kappa},\qquad
 \env(a)=\max_{b\in\A}g(a,b),\qquad
 Z=\int e^{\env(a)}\,d\pref(a).
 \label{eq:gdefinition}
\end{equation}
Here $\mathcal P(\A)$ denotes the probability measures on $\A$; the reference may have atoms or lower-dimensional support.

\subsection{Existence and properties of the regularizer}
\label{app:regularizer}
Eliminating the intermediate law in~\eqref{eq:joint} gives
\begin{equation}
 \KL_\kappa(\pi\|\pref)
 =\inf_{\mu\in\mathcal P(\A)}\left\{\KL(\mu\|\pref)+\frac{W_2^2(\mu,\pi)}{2\kappa}\right\}.
 \label{eq:smoothedkl}
\end{equation}
Continuity and compactness imply that each maximum in~\eqref{eq:gdefinition} is attained.
The measurable maximum theorem \citep{aliprantis2006infinite} gives continuity of $\env$ and a nonempty compact maximizing correspondence with a measurable selection $\prox$.
Boundedness of $\env$ gives $0<Z<\infty$.

For fixed $\pi$, the infimum in~\eqref{eq:smoothedkl} is attained because $\mathcal P(\A)$ is weakly compact, relative entropy is weakly lower semicontinuous, and $W_2$ metrizes weak convergence on compact $\A$.
Taking $\mu=\pref$ gives a finite candidate.
Consequently,
\begin{equation}
 0\le\KL_\kappa(\pi\|\pref)
 \le\min\left\{\KL(\pi\|\pref),\frac{W_2^2(\pi,\pref)}{2\kappa}\right\}.
 \label{eq:regbounds}
\end{equation}
Since the infimum is attained, $\KL_\kappa(\pi\|\pref)=0$ if and only if $\pi=\pref$: a minimizer must make both nonnegative terms vanish.

The bound~\eqref{eq:regbounds} stays finite when $\pi$ is not absolutely continuous with respect to $\pref$, so the regularizer allows movement outside the reference support at finite cost.

\subsection{Proof of Theorem~\ref{thm:factorization}}
For probability measures $\mu,\pi$, let $\Pi(\mu,\pi)$ be their couplings.
By the Kantorovich definition, $W_2^2(\mu,\pi)=\min_{\Gamma\in\Pi(\mu,\pi)}\int\|b-a\|^2\,d\Gamma(a,b)$.
Since the second marginal is unconstrained in the joint maximization, substituting the coupling representation into~\eqref{eq:joint} yields
\begin{align}
 \sup_{\mu,\pi}\left\{\beta\E_\pi Q-\KL(\mu\|\pref)-\frac{W_2^2(\mu,\pi)}{2\kappa}\right\}
 &=\sup_\mu\left\{-\KL(\mu\|\pref)+
 \sup_{\Gamma:\Gamma_1=\mu}\int g(a,b)\,d\Gamma(a,b)\right\}.
 \label{eq:eliminate}
\end{align}

Disintegrate $\Gamma(da,db)=\mu(da)\Gamma_a(db)$.
For every anchor $a$, $\int g(a,b)\,d\Gamma_a(b)\le\env(a)$, and the deterministic kernel concentrated at $\prox(a)$ attains equality.
Hence the right-hand side of~\eqref{eq:eliminate} is
\begin{equation}
 \sup_\mu\big\{\E_\mu\env-\KL(\mu\|\pref)\big\}.
 \label{eq:gibbsproblem}
\end{equation}
To verify the Gibbs variational formula \citep{dupuis1997weak} directly, define $d\mu^+=Z^{-1}e^{\env}d\pref$.
For every $\mu$ of finite relative entropy,
\begin{equation}
 \KL(\mu\|\mu^+)
 =\KL(\mu\|\pref)-\E_\mu\env+\log Z.
 \label{eq:gibbsidentity}
\end{equation}
It follows that~\eqref{eq:gibbsproblem} equals $\log Z$, uniquely attained at $\mu^+$.

Let $\Gamma^+=(\mathrm{id},\prox)_\#\mu^+$ and $\pi^+=(\prox)_\#\mu^+$.
This pair and coupling attain $\log Z$ in the coupling problem.
Their joint objective in~\eqref{eq:joint} is at least this value because $W_2^2(\mu^+,\pi^+)$ cannot exceed the cost of $\Gamma^+$.
It also cannot exceed the global supremum $\log Z$.
Thus equality holds, which proves attainment, the factorization, and the optimality of $\Gamma^+$ as a quadratic-cost coupling for its marginals.

\subsection{Proof of Lemma~\ref{lem:gradient} and boundary conditions}
\label{app:properties}
\label{app:gradient}
\begin{theorybox}
\begin{lemma}[Envelope gradient]
\label{lem:gradient}
If the maximizing endpoint in~\eqref{eq:prox} is unique at $a$, then $\env$ is differentiable there and~\eqref{eq:gradient} holds.
\end{lemma}
\end{theorybox}

Extend $\env$ to anchors in $\R^d$ using the same maximization over $b\in\A$.
Expanding the quadratic gives
\begin{equation}
 \env(a)+\frac{\|a\|^2}{2\kappa}
 =\max_{b\in\A}\left\{\beta Q(b)-\frac{\|b\|^2}{2\kappa}
                         +\frac{\langle a,b\rangle}{\kappa}\right\}.
 \label{eq:semiconvex}
\end{equation}
The right-hand side is finite and convex, with locally bounded slopes because $\A$ is compact.
Hence $\env$ is locally Lipschitz and differentiable Lebesgue-almost everywhere.
The subdifferential of the convex function in~\eqref{eq:semiconvex} is the convex hull of $b/\kappa$ over maximizing $b$.
At a unique maximizer, subtracting the quadratic gradient yields~\eqref{eq:gradient}.
Conversely, distinct maximizers give distinct slopes, so differentiability fails there.
A reference law with atoms can charge the Lebesgue-null set of nondifferentiable points, so the smooth actor derivation assumes a unique maximizer.

Suppose now that $\A$ is convex and $Q$ is continuously differentiable on a neighborhood of $\A$.
At every global maximizer $b^*=\prox(a)$,
\begin{equation}
 \left\langle\beta\nabla Q(b^*)-\frac{b^*-a}{\kappa},\ b-b^*\right\rangle\le0,
 \qquad b\in\A.
 \label{eq:optimality}
\end{equation}
For a closed convex set, the Euclidean nearest point $P_\A(z)=\arg\min_{b\in\A}\|b-z\|$ is unique, and $P_\A$ is nonexpansive \citep{rockafellar1998variational}; on a box, it is coordinatewise clipping.
With the outward normal cone $N_\A(b^*)=\{w:\langle w,b-b^*\rangle\le0\text{ for all }b\in\A\}$, condition~\eqref{eq:optimality} is equivalent to
\begin{equation}
 \beta\nabla Q(b^*)-\frac{b^*-a}{\kappa}\in N_\A(b^*),
 \qquad b^*=P_\A\big(a+\kappa\beta\nabla Q(b^*)\big).
 \label{eq:normalcone}
\end{equation}
At an interior optimum the normal cone vanishes, so $\nabla\env(a)=\beta\nabla Q(b^*)$.
At a boundary optimum this equality generally fails; the displacement is the correct envelope gradient.
For a nonconcave proximal objective, a fixed point is a stationary point that need not be a global maximizer.

\subsection{Proof of Proposition~\ref{prop:improvement}}
\label{app:improvement}
By proximal optimality and feasibility of $b=a$,
\begin{equation}
 \beta Q(\prox(a))=\env(a)+\frac{\|\prox(a)-a\|^2}{2\kappa},
 \qquad \env(a)\ge\beta Q(a).
 \label{eq:pointwisegain}
\end{equation}
The Gibbs identity~\eqref{eq:gibbsidentity} at $\mu=\mu^+$ implies $\E_{\mu^+}\env=\log Z+\KL(\mu^+\|\pref)$.
Jensen's inequality gives $\log Z\ge\E_{\pref}\env\ge\beta\E_{\pref} Q$.
Taking expectations in~\eqref{eq:pointwisegain} therefore proves~\eqref{eq:improvement}.

For the displacement bound, set $b=a$ in~\eqref{eq:optimality} and apply Cauchy--Schwarz:
\begin{equation}
 \frac{\|b^*-a\|^2}{\kappa}
 \le\beta\langle\nabla Q(b^*),b^*-a\rangle
 \le\beta G\|b^*-a\|.
\end{equation}
Dividing by the nonzero displacement proves the claim; a zero displacement satisfies it directly.
The same bound holds for every fixed-point iterate after the initial anchor.

Equation~\eqref{eq:pointwisegain} also gives the pointwise statement
\begin{equation}
 Q(\prox(a))-Q(a)\ge\frac{\|\prox(a)-a\|^2}{2\kappa\beta}.
 \label{eq:localgain}
\end{equation}

\subsection{Limiting behavior and scope}
\label{app:limits}
Let $D=\operatorname{diam}(\A)$ and $B_Q=\operatorname{osc}_{\A}(\beta Q)$.
For a maximizer,~\eqref{eq:pointwisegain} implies $\|\prox(a)-a\|\le\sqrt{2\kappa B_Q}$.
By uniform continuity of $\beta Q$, its modulus of continuity $\omega$ then gives
\begin{equation}
 0\le\env(a)-\beta Q(a)\le\omega(\sqrt{2\kappa B_Q})\longrightarrow0
 \quad\text{as }\kappa\downarrow0,
\end{equation}
uniformly in $a$.
Consequently the intermediate law approaches the ordinary $\beta Q$ tilt in total variation, and the transport approaches the identity uniformly.

As $\kappa\to\infty$, $\max_{\A}\beta Q-D^2/(2\kappa)\le\env(a)\le\max_{\A}\beta Q$.
Thus $\mu^+\to\pref$ in total variation and every accumulation point of $\prox(a)$ maximizes $Q$.

\section{Approximate solves and the unedited tilt}
\label{app:approximation}

\subsection{Convergence and the one-iteration case}
\label{app:contraction}
Assume $\A$ is compact and convex, $\|\nabla Q\|\le G$, and $\nabla Q$ is $L$-Lipschitz.
Define
\begin{equation}
 \Phi_a(y)=P_\A\big(a+\kappa\beta\nabla Q(y)\big),\qquad c=\kappa\beta L.
\end{equation}
Nonexpansiveness of projection implies $\|\Phi_a(y)-\Phi_a(z)\|\le c\|y-z\|$.
If $c<1$, Banach's fixed-point theorem gives a unique fixed point.
A global maximizer exists by compactness and is a fixed point by~\eqref{eq:normalcone}; therefore this unique point is $\prox(a)$.
Starting from $y_0=a$,
\begin{equation}
 \|y_M-\prox(a)\|\le c^M\|a-\prox(a)\|
 \le c^M\kappa\beta G.
 \label{eq:iterationerror}
\end{equation}
For the residual $r_M=\|y_M-\Phi_a(y_M)\|$, the triangle inequality gives
\begin{equation}
 \|y_M-\prox(a)\|
 \le r_M+c\|y_M-\prox(a)\|
 \quad\Longrightarrow\quad
 \|y_M-\prox(a)\|\le\frac{r_M}{1-c}.
 \label{eq:residual}
\end{equation}
The corresponding terminal-score error is bounded by
\begin{equation}
 \left\|\frac{y_M-a}{\kappa}-\nabla\env(a)\right\|
 \le\min\left\{c^M\beta G,\frac{r_M}{\kappa(1-c)}\right\}.
 \label{eq:seederror}
\end{equation}
The residual bounds the distance to the global maximizer only under the contraction condition; otherwise it measures the violation of the fixed-point equation.
The solver~\eqref{eq:solver} iterates the relaxed map $y\mapsto P_\A\big(y+\rho(w-y)\big)$, where $w=a+\kappa\beta\nabla Q(y)$ and $\rho=1/2$ in our runs.
It has the fixed points of $\Phi_a$, because $y=P_\A\big(y+\rho(w-y)\big)$ holds exactly when $\langle w-y,b-y\rangle\le0$ for all $b\in\A$, whatever $\rho\in(0,1]$.
Since $P_\A$ is nonexpansive, the relaxed map is Lipschitz with constant $1-\rho(1-c)$, so the bounds above hold with $c$ replaced by $1-\rho(1-c)$ and with the residual of the relaxed map.

\paragraph{One iteration.}
\label{app:oneiteration}
With $M=1$ and inactive clipping,
\begin{equation}
 \aprox(a)=a+\rho\kappa\beta\nabla Q(a),\qquad
 -\frac{\aprox(a)-a}{\kappa}=-\rho\beta\nabla Q(a).
 \label{eq:oneiteration}
\end{equation}
The actor seed is thus the unmodified critic seed scaled by $\rho$, while the executed and bootstrap actions still move by this single step.
With active clipping, the seed is the feasible displacement divided by $-\kappa$.

\subsection{Implementation and critic errors}
The factorization separates the error of the learned anchor law from that of the proximal solve.
Let $\widehat\mu\ll\pref$ have finite relative entropy, let $\widehat T:\A\to\A$ be measurable, and set $\widehat\pi=\widehat T_\#\widehat\mu$.
Define the pointwise proximal suboptimality
\begin{equation}
 e(a)=\env(a)-\left[\beta Q(\widehat T(a))
                  -\frac{\|\widehat T(a)-a\|^2}{2\kappa}\right]\ge0,
 \label{eq:proxgap}
\end{equation}
and the achieved joint value using this explicit coupling,
\begin{equation}
 \mathcal V(\widehat\mu,\widehat T)
 =\beta\E_{\widehat\pi}Q-\KL(\widehat\mu\|\pref)
 -\frac{\E_{\widehat\mu}\|\widehat T(a)-a\|^2}{2\kappa}.
\end{equation}
Substituting~\eqref{eq:proxgap} into~\eqref{eq:gibbsidentity} gives the identity
\begin{equation}
 \log Z-\mathcal V(\widehat\mu,\widehat T)
 =\underbrace{\KL(\widehat\mu\|\mu^+)}_{\text{anchor-law error}}
  +\underbrace{\E_{\widehat\mu}e(a)}_{\text{proximal error}}.
 \label{eq:errorsplit}
\end{equation}
Since the Wasserstein cost is no larger than the cost of the explicit coupling,
\begin{equation}
 0\le\log Z-\left[\beta\E_{\widehat\pi}Q-\KL_\kappa(\widehat\pi\|\pref)\right]
 \le\KL(\widehat\mu\|\mu^+)+\E_{\widehat\mu}e.
 \label{eq:marginalgap}
\end{equation}
This relates the executed law to the ideal endpoint objective.
The decomposition also gives the approximate improvement bound
\begin{align}
 \beta\big(\E_{\widehat\pi}Q-\E_{\pref} Q\big)
 &\ge\KL(\widehat\mu\|\pref)
 +\frac{\E_{\widehat\mu}\|\widehat T(a)-a\|^2}{2\kappa}
 -\KL(\widehat\mu\|\mu^+)-\E_{\widehat\mu}e.
 \label{eq:approxgain}
\end{align}
Here $\widehat\mu$ is the sampler's probability law, not a finite-batch empirical measure.
Its mismatch can include actor approximation and numerical sampling error.
A small empirical adjoint loss alone does not bound this KL.

For a numerical solver, $g(a,\widehat T(a))-\beta Q(a)\ge0$ is easy to check and guarantees~\eqref{eq:localgain} for the returned endpoint.
Fixed-point iteration does not guarantee this test for arbitrary $M$ outside the contraction regime.

\paragraph{Critic value errors.}
For continuous critics $Q$ and $\widetilde Q$ with $\|Q-\widetilde Q\|_\infty\le\epsilon$, write $U,\widetilde U$ for their envelopes and $Z,\widetilde Z$ for their normalizers.
Taking maxima of functions whose values differ by at most $\beta\epsilon$ gives
\begin{equation}
 \|U-\widetilde U\|_\infty\le\beta\epsilon,
 \qquad |\log Z-\log\widetilde Z|\le\beta\epsilon.
 \label{eq:criticsensitivity}
\end{equation}
The corresponding optimal anchor laws satisfy
\begin{equation}
 \left|\log\frac{d\mu^+}{d\widetilde\mu^+}(a)\right|
 \le2\beta\epsilon\qquad\pref\text{-almost surely}.
\end{equation}
Nearly tied maxima can switch under arbitrarily small value perturbations, so gradient or transport stability requires additional regularity.

\subsection{The unedited tilt followed by transport}
\label{app:sequential}
\begin{figure}[ht]
\centering
\includegraphics[width=0.6\linewidth]{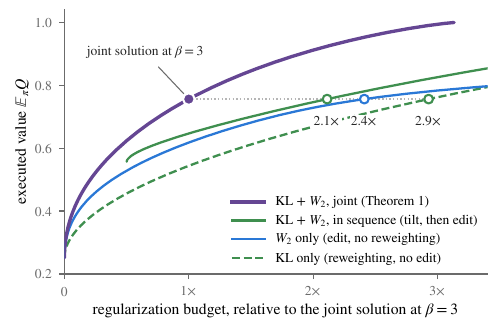}
\caption{\textbf{Joint optimization reaches the highest value at every budget.} Best executed value reached within a regularization budget $\KL(\mu\|\pref)+W_2^2(\mu,\pi)/(2\kappa)$ on the critic of Figure~\ref{fig:toy} when the two terms are optimized jointly (Theorem~\ref{thm:factorization}), in sequence (the critic tilt, then the same edit), or one at a time. Budgets are relative to the joint solution at $\beta=3$ (filled marker); open markers give the budget the others need to reach its value.}
\label{fig:frontier}
\end{figure}

Proposition~\ref{prop:sequential} edits the critic tilt with the \emph{exact} proximal map, which separates the choice of anchor law from editor approximation.
Let $d\mu_Q=Z_Q^{-1}e^{\beta Q}d\pref$ and let $\Delta=\env-\beta Q\ge0$ be the correction gain.
Then $d\mu^+=e^\Delta d\mu_Q/\E_{\mu_Q}e^\Delta$: the optimal anchor law reweights the ordinary tilt by the value available through a penalized correction.
Substituting $\widehat\mu=\mu_Q$ and $\widehat T=\prox$ in~\eqref{eq:errorsplit} gives
\begin{equation}
 \log Z-\mathcal V(\mu_Q,\prox)
 =\KL(\mu_Q\|\mu^+)
 =\log\E_{\mu_Q}e^\Delta-\E_{\mu_Q}\Delta.
 \label{eq:sequentialgap_appendix}
\end{equation}
All terms are finite because $Q$ and $\env$ are bounded.
Strict convexity of the exponential implies that the gap is zero exactly when $\Delta$ is constant $\mu_Q$-almost surely.
The gap is exact for the joint objective at the pair $(\mu_Q,(\prox)_\#\mu_Q)$, because the proximal coupling $(\mathrm{id},\prox)_\#\mu$ has minimal transport cost for \emph{any} anchor law $\mu$: for a competing coupling with the same marginals, $g(a,b)\le\env(a)$ bounds its expected penalized value by $\E_\mu\env$, which the proximal coupling attains, and the expected endpoint value is fixed by the second marginal.
It is only an upper bound on the reduced endpoint-objective gap in~\eqref{eq:marginalgap}, which can optimize over a different intermediate law.
\paragraph{The one-dimensional example.}
Figure~\ref{fig:toy} uses $\A=[-1,1]$, the critic $Q(a)=0.6\exp[-(a+0.4)^2/(2\cdot0.2^2)]+\exp[-(a-0.55)^2/(2\cdot0.04^2)]$, the reference $\pref\propto0.55\,\mathcal N(-0.35,0.3^2)+0.45\,\mathcal N(0.25,0.3^2)$ restricted to $\A$, $\beta=3$, and $\kappa=0.02$, solved exactly on a grid of 4{,}001 actions.
Figure~\ref{fig:frontier} compares four ways to spend the same regularization budget $R(\mu,\pi)=\KL(\mu\|\pref)+W_2^2(\mu,\pi)/(2\kappa)$: the joint KL + $W_2$ solution as $\beta$ varies; the two terms in sequence, the critic tilt at varying temperature followed by the same edit; $W_2$ alone, the reference edited at varying strength; and KL alone, the critic tilt without an edit.
Because Theorem~\ref{thm:factorization} maximizes $\beta\E_\pi Q-R(\mu,\pi)$ for every $\beta$, the joint solution lies above the other three at every budget, and they need two to three times its budget to reach its value.
Placing KL or $W_2$ on both terms gives no new option either: as shown next, it reduces to a pure reweighting or a pure transport of the reference.

\paragraph{Other assignments of the two divergences.}
With KL on both terms, $\max_{\mu,\pi}\{\beta\E_\pi Q-\KL(\mu\|\pref)-\KL(\pi\|\mu)/c\}$, the inner maximization gives $\pi\propto\mu\,e^{c\beta Q}$ and the outer one $\mu\propto\pref\exp\{e^{c\beta Q}/(cN)\}$ with $N=\E_\mu e^{c\beta Q}$.
The executed law is then the reference reweighted by a function of $Q(a)$ alone: an anchor is favored for its own value, whatever a move could reach, and $\pi$ stays on the support of $\pref$.
With $W_2$ on both terms, the geodesic property of $W_2$ on a convex domain gives $\inf_\mu\{W_2^2(\pref,\mu)/(2\kappa_1)+W_2^2(\mu,\pi)/(2\kappa_2)\}=W_2^2(\pref,\pi)/(2(\kappa_1+\kappa_2))$, a single transport of the reference without reweighting.
With $W_2$ on the generated law and KL on the edit, the flow would have to transport the reference and the executed law would have to be a reweighting of the generated one, which a per-sample edit cannot realize.

\section{Adjoint learning and iQAM}
\label{app:adjoint}

\subsection{Reference field, time grid, and action coordinates}
\label{app:coordinates}
Training paths follow the current field $v_\theta$ and the backward Jacobians use $\vref$ (Section~\ref{sec:prelim}); sampling the paths from the reference instead would be a different training rule, for which the current-policy adjoint argument cannot simply be reused.
The exact tilt interpretation assumes that the reference field realizes the interpolation marginals, the memoryless process is well defined with its limiting initial law, and the admissible control class can attain the control optimum \citep{domingo2025adjoint,domingo2026smp}.

\paragraph{Time grid and singular endpoints.}
The continuous coefficients are singular at $t=0$ and the noise vanishes at $t=1$, so an implementation must fix a time grid, an initialization, an endpoint treatment, and a loss quadrature.
We write $0\le t_0<\cdots<t_K$ and $\tau_i=t_i+\varepsilon$, $\varepsilon\ge0$, for the working adjoint denominator, so $\tau_i>0$ for $i\ge1$.
A strictly positive lower time cutoff corresponds to $\varepsilon=0$ on a truncated grid; a shifted denominator corresponds to $\varepsilon>0$.

A discrete path update with a shifted drift reads
\begin{equation}
 x_{i+1}=x_i+h_i\left(2v_\theta(x_i,t_i\mid s)-\frac{x_i}{\tau_i}\right)
                  +\sigma_i\sqrt{h_i}\,\xi_i,
 \qquad \xi_i\sim\mathcal N(0,I).
 \label{eq:discretepath}
\end{equation}
The loss sums over evaluation sites with finite, strictly positive $\sigma_i$, using quadrature weights $w_i$:
\begin{equation}
 \widehat\Lam=\sum_{i\in\mathcal I}w_i
 \left\|\frac{2(v_\theta(x_i,t_i\mid s)-\vref(x_i,t_i\mid s))}{\sigma_i}
           +\sigma_i\lambda_i\right\|^2.
 \label{eq:discreteloss}
\end{equation}

In simulation we follow QAM's implementation \citep{li2026qam}: on the uniform grid $t_i=i/K$ ($h=1/K$), the coefficient $1/t$ is evaluated at the right endpoint $t_{i+1}$ of each interval, where it is finite.
The path update for $i\le K-2$ is~\eqref{eq:discretepath} with $x_i/t_{i+1}$ in place of $x_i/\tau_i$, followed by the deterministic step $x_K=x_{K-1}+h\,\vref(x_{K-1},t_{K-1}\mid s)$; the loss~\eqref{eq:discreteloss} sums over all $K$ sites with $w_i=1$ and $\sigma_i^2=2(1-t_i+h)/t_{i+1}$.
The backward recursion multiplies $\lambda_{i+1}$ by $1-h/t_{i+1}=t_i/t_{i+1}$, so $\tau_i=t_i$ ($\varepsilon=0$) in Appendix~\ref{app:iqam}.

\paragraph{Direct student outputs and action coordinates.}

The student flow generates complete actions.
Let $u$ be its raw endpoint and $a=C_s(u)\in\A$ the action after any fixed coordinate conversion or clipping.
For the reference endpoint law $\nu_{\mathrm{ref}}$, the action reference is $\pref=(C_s)_\#\nu_{\mathrm{ref}}$.

The action-space envelope tilt is realized by the raw-space law $d\nu^+(u)=Z^{-1}e^{\env(C_s(u))}d\nu_{\mathrm{ref}}(u)$: for any bounded measurable $\psi$, $\E_{\nu^+}\psi(C_s(u))=Z^{-1}\int\psi(a)e^{\env(a)}d\pref(a)=\E_{\mu^+}\psi(a)$, so $(C_s)_\#\nu^+=\mu^+$ even if $C_s$ is not invertible.
At differentiable points with a unique proximal maximizer, the terminal seed is
\begin{equation}
 \lambda_K=-D C_s(u_K)^\top
 \frac{\prox(C_s(u_K))-C_s(u_K)}{\kappa}.
 \label{eq:decodedseed}
\end{equation}
The executed action is $\prox(C_s(u_K))$, approximated using $\aprox$.
With direct outputs in the chosen action coordinates and no further clipping, $C_s$ is the identity and the main-text seed applies.
In simulation, $C_s$ clips the flow endpoint to the action box, $a=\operatorname{clip}(x_K)$ (the $\bar x_K$ of Algorithm~\ref{alg:SFEdit}); the solver starts from $a$, keeps it as the anchor, and clips every iterate.
The terminal signal $\lambda_K=-(\aprox(a)-a)/\kappa$ is~\eqref{eq:decodedseed} with the straight-through derivative, $DC_s(u_K)^\top$ replaced by the identity: on a saturated coordinate, where the exact derivative of the clip is zero, the displacement is zero or directed into the box, and the signal is $-1/\kappa$ times it.
QAM differentiates a critic whose action input is clipped, so its signal vanishes on saturated coordinates, and comparisons between the two targets include this difference.

\subsection{iQAM: derivation and scope}
\label{app:iqam}

For a sampled path, write $J(t)=\nabla_x\vref(x_t,t\mid s)$ and $\tau(t)=t+\varepsilon$ for the numerical denominator, with $\varepsilon\ge0$; in simulation $\varepsilon=0$, which gives the factor $d_i=t_i/t_{i+1}$ of Section~\ref{sec:practical} (Appendix~\ref{app:coordinates}).
The adjoint obeys $\dot\lambda=-2J^\top\lambda+\lambda/\tau$.
Setting $\lambda=\tau z$ removes the scalar term, in the spirit of the exponential integrators used for diffusion sampling \citep{zhang2023deis,lu2022dpmsolver}.
An explicit Euler step in $z$, from $t_{i+1}$ to $t_i$, gives
\begin{equation}
 \lambda_i=d_i\lambda_{i+1}
 +\vio{d_i}\,2h_iJ_i^{\top}\lambda_{i+1},
 \qquad d_i=\frac{\tau_i}{\tau_{i+1}},\quad h_i=t_{i+1}-t_i,
 \label{eq:iqam}
\end{equation}
where $J_i$ is the Jacobian on $[t_i,t_{i+1}]$: $J(t_{i+1})$ for the Euler step, and $\nabla_x\vref(x_i,t_{i+1}\mid s)$, taken at the state $x_i$, in our simulation code and in QAM's (line~\ref{line:iqam} of Algorithm~\ref{alg:SFEdit}).
The violet factor is the only change from direct Euler in $\lambda$~\eqref{eq:plainEuler}.
Proposition~\ref{prop:iqam} collects its properties, which the paragraphs below prove; the norm bound and the weight comparison hold for either choice of $J_i$.

\begin{proposition}[Properties of iQAM]
\label{prop:iqam}
Fix a path and a grid $0\le t_0<\cdots<t_K$ with $\tau_i=t_i+\varepsilon$ and $\varepsilon\ge0$, so that $\tau_0=0$ is allowed, and take $J_i=J(t_{i+1})$ in~\eqref{eq:iqam}.
The iQAM update~\eqref{eq:iqam} is a right-endpoint approximation to the exact integral formula~\eqref{eq:variation}.
If $\|J_j\|\le L_v$, its iterates satisfy
\begin{equation}
 \|\lambda_i\|\le\frac{\tau_i}{\tau_K}
 e^{2L_v(t_K-t_i)}\|\lambda_K\|.
\end{equation}
If $J(t)^\top\lambda(t)$ is constant on one interval, iQAM's scalar quadrature weight is closer to the exact weight than direct Euler's.
Both schemes have first-order global accuracy for time-Lipschitz $J$, for every $\varepsilon\ge0$.
\end{proposition}

\paragraph{Integrating factor.}
With $\lambda(t)=\tau(t)z(t)$ and $\dot\tau=1$, the scalar terms of the adjoint equation cancel:
\begin{equation}
 z+\tau\dot z=-2\tau J^\top z+z,
 \qquad \dot z=-2J^\top z.
\end{equation}
Integrating backward from $t_{i+1}$ to $t_i$ and multiplying by $\tau_i$ gives
\begin{equation}
 \lambda_i=\frac{\tau_i}{\tau_{i+1}}\lambda_{i+1}
 +2\int_{t_i}^{t_{i+1}}\frac{\tau_i}{\tau(t)}J(t)^\top\lambda(t)\,dt,
 \label{eq:variation}
\end{equation}
and the explicit right-endpoint rule for the integral in the $z$ variable yields~\eqref{eq:iqam}.
Direct explicit Euler in $\lambda$ instead gives
\begin{equation}
 \lambda_i^{\mathrm E}
 =\left(1-\frac{h_i}{\tau_{i+1}}\right)\lambda_{i+1}
   +2h_iJ_i^\top\lambda_{i+1}
 =\frac{\tau_i}{\tau_{i+1}}\lambda_{i+1}
   +2h_iJ_i^\top\lambda_{i+1}.
 \label{eq:plainEuler}
\end{equation}
If $J=0$, the exact solution is proportional to $\tau$ and both formulas are exact; they differ only in the Jacobian increment.

\paragraph{Local analysis with a frozen Jacobian.}
If $J(t)=J$ is constant on an interval, the exact propagator is
\begin{equation}
 \lambda_i=\frac{\tau_i}{\tau_{i+1}}e^{2h_iJ^\top}\lambda_{i+1}.
 \label{eq:constantJ}
\end{equation}
For a scalar eigenvalue $j$ of $J$, the exact, direct-Euler, and iQAM multipliers are
\begin{equation}
 d_i e^{2h_i j},\qquad d_i+2h_i j,\qquad d_i(1+2h_i j).
\end{equation}
iQAM keeps the exact scalar factor and approximates only the exponential, which removes the scalar--Jacobian cross-term of direct Euler.
Higher-order terms can have either sign, and because the Jacobian part stays explicit, propagation can still be inaccurate or unstable when $|h_ij|$ is large.

\paragraph{Norm bound and accuracy.}
\label{app:iqambound}
The integrating factor gives a stability bound on arbitrary grids.
If $\|J_j\|\le L_v$ and $\tau_{j+1}>0$, then
\begin{equation}
 \|\lambda_i\|
 \le\frac{\tau_i}{\tau_K}\prod_{j=i}^{K-1}(1+2h_jL_v)\,\|\lambda_K\|
 \le\frac{\tau_i}{\tau_K}e^{2L_v(t_K-t_i)}\|\lambda_K\|,
 \label{eq:iqamnorm}
\end{equation}
by taking operator norms in $\lambda_j=d_j(I+2h_jJ_j^{\top})\lambda_{j+1}$, telescoping the $d_j$, and using $1+x\le e^x$; for bounded measurable $J(t)$, Gronwall's inequality gives the same bound for the continuous equation.

If $J$ is Lipschitz along a fixed path, Euler's method for $z$ has a global $O(h_{\max})$ error for every $\varepsilon\ge0$, because the equation for $z$ does not contain $\tau$, and multiplication by bounded $\tau$ preserves that order.
Direct Euler has the same order: applied to the exact solution, its step differs from the iQAM step by $2h_i^2J(t_{i+1})^\top z(t_{i+1})$, so its local error is $O(h_i^2)$ for every $\tau$, and its propagator $d_iI+2h_iJ_i^\top$ has norm at most $1+2h_iL_v$.
Along a stochastic trajectory $J$ need not be Lipschitz in time, and forward sampling error, stochastic quadrature, and the right-endpoint evaluation of $1/t$ in the path update need their own analysis.

\paragraph{Quadrature weights.}
If $J(t)^\top\lambda(t)$ is constant on an interval, its exact weight in~\eqref{eq:variation} and the weights of direct Euler and iQAM are
\begin{equation}
 w_*=\tau_i\log\left(1+\frac{h_i}{\tau_i}\right),
 \qquad w_{\mathrm E}=h_i,\qquad
 w_{\mathrm I}=\frac{h_i\tau_i}{\tau_{i+1}}.
\end{equation}
With $r=h_i/\tau_i>0$,
\begin{equation}
 \frac{w_{\mathrm I}}{h_i}=\frac{1}{1+r}
 \le\frac{w_*}{h_i}=\frac{\log(1+r)}{r}\le1=\frac{w_{\mathrm E}}{h_i},
\end{equation}
and iQAM is the closer weight in absolute error:
\begin{equation}
 \frac{\log(1+r)}{r}-\frac{1}{1+r}
 \le1-\frac{\log(1+r)}{r}.
 \label{eq:weightineq}
\end{equation}
Inequality~\eqref{eq:weightineq} is equivalent to $\varphi(r)\ge0$ for $\varphi(r)=r(2+r)/(2(1+r))-\log(1+r)$, which holds because $\varphi(0)=0$ and $\varphi'(r)=r^2/(2(1+r)^2)\ge0$.

In simulation ($t_i=ih$, $\varepsilon=0$; Appendix~\ref{app:coordinates}) the factor is $d_i=i/(i+1)$, so the early factors remain $0$, $1/2$, and $2/3$ as $K$ grows while the intervals shrink.
On the first interval, where $\tau_0=0$ and $r\to\infty$, iQAM returns $\lambda_0=0$, the exact adjoint $\lambda=\tau z$ at $t_0$, and direct Euler returns $2h_0J_0^\top\lambda_1$.
The schemes differ most on the early intervals, where the exact adjoint is of order $\tau$: the local error of iQAM is proportional to $\tau_i$, whereas the extra term of direct Euler derived above is independent of $\tau_i$.
With $K=4$, direct Euler weights the Jacobian increment by $2$, $3/2$, and $4/3$ times the iQAM weight on the other three intervals.

\section{Simulation setup}
\label{app:implementation}
\label{app:protocol}

\subsection{Implementation and hyperparameters}
\label{app:networks}
\label{app:fields}
\label{app:solverasrun}
\label{app:criticasrun}
SFEdit builds on the implementation of QAM \citep{li2026qam}, and all methods share its networks, optimizer, and replay.
The actor and the behavior field are MLPs with four hidden layers of width 512, and the critic is an ensemble of ten such MLPs with layer normalization; the backup uses the ensemble mean minus $\rho_{\mathrm{pes}}$ times the ensemble standard deviation.
As in Q-chunking and QAM \citep{li2025chunking,li2026qam}, the replay buffer holds the offline dataset and all online transitions, and a training sample is a window of $H$ consecutive steps.
The behavior field is trained by flow matching, its Polyak average is the reference $\vref$, and the actor is trained by $\Lam$.
The transport runs iteration~\eqref{eq:solver} from the clipped flow endpoint (Appendix~\ref{app:coordinates}) at both the executed and the bootstrap action.
Tables~\ref{tab:hparams} and~\ref{tab:perdomain} list the hyperparameters.
All tilt-based methods share $\beta=3$, and SFEdit adds the movement scale $\kappa$.

\begin{table}[ht]
\centering\small
\caption{Hyperparameters in simulation; Table~\ref{tab:perdomain} gives the per-domain settings.}
\label{tab:hparams}
\begin{tabular}{@{}ll@{}}
\toprule
Hyperparameter & Value\\
\midrule
Optimizer, learning rate, batch size & Adam, $3\times10^{-4}$, 256\\
Networks & MLPs with four hidden layers of width 512\\
Critic ensemble, target update rate & 10, 0.005\\
Flow steps $K$ & 10\\
Inverse temperature $\beta$ & 3\\
Movement scale $\kappa$ (SFEdit) & 0.02; 0.2 in antmaze-giant\\
Solver iterations $M$, relaxation $\rho$ (SFEdit) & 4, 1/2\\
\bottomrule
\end{tabular}
\end{table}

\begin{table}[ht]
\centering\small
\caption{Per-domain settings; the movement scale $\kappa$ applies to SFEdit.}
\label{tab:perdomain}
\begin{tabular}{>{\raggedright\arraybackslash}p{0.44\linewidth}cccc}
\toprule
Domain & Discount $\gamma$ & Horizon $H$ & Pessimism $\rho_{\mathrm{pes}}$ & $\kappa$\\
\midrule
antmaze-giant & 0.995 & 1 & 0.5 & 0.2\\
antmaze-large & 0.995 & 1 & 0.5 & 0.02\\
humanoidmaze-medium & 0.995 & 1 & 0.0 & 0.02\\
humanoidmaze-large & 0.999 & 1 & 0.0 & 0.02\\
cube-triple & 0.995 & 5 & 0.5 & 0.02\\
cube-double, cube-quadruple, puzzle-$3{\times}3$, puzzle-$4{\times}4$, scene & 0.99 & 5 & 0.5 & 0.02\\
\bottomrule
\end{tabular}
\end{table}

\subsection{Tasks and evaluation}
\label{app:domains}
\label{app:weakstarts}
\label{app:onlinetraining}
\label{app:evaluation}
\label{app:statistics}
Table~\ref{tab:domains} lists the ten OGBench domains \citep{park2025ogbench}, each with five tasks.
Every task starts from one offline QAM checkpoint with at most 10\% success, shared by all methods and seeds.
Each method then trains for 500k environment steps, and each run is evaluated every 50k steps on 50 episodes with a fixed evaluation seed.
We report the mean over five seeds per task, five tasks per domain, and ten domains (Table~\ref{tab:domainscores}).
For the 6.9-point lead of SFEdit over QAM, a two-sided permutation test that exchanges the method labels among the ten runs of each task (20{,}000 permutations) gives $p=1.5\times10^{-4}$; with the 50 tasks as the unit, a paired $t$-test gives $p=0.037$ and a Wilcoxon signed-rank test $p=0.065$.

\begin{table}[ht]
\centering\small
\caption{Domains, environment names, and dataset settings. Training datasets follow the setting released with QAM.
Task identifiers follow the pattern \texttt{\{prefix\}-singletask-\allowbreak task\{1..5\}-v0}.}
\label{tab:domains}
\begin{tabular}{llc}
\toprule
Domain & Environment prefix & Dataset\\
\midrule
antmaze-giant & \texttt{antmaze-giant-navigate} & standard\\
antmaze-large & \texttt{antmaze-large-navigate} & standard\\
humanoidmaze-medium & \texttt{humanoidmaze-medium-navigate} & standard\\
humanoidmaze-large & \texttt{humanoidmaze-large-navigate} & standard\\
cube-double & \texttt{cube-double-play} & standard\\
cube-triple & \texttt{cube-triple-play} & standard\\
cube-quadruple & \texttt{cube-quadruple-play} & 100M\\
puzzle-$3{\times}3$ & \texttt{puzzle-3x3-play} & standard\\
puzzle-$4{\times}4$ & \texttt{puzzle-4x4-play} & 100M\\
scene & \texttt{scene-play} & standard\\
\bottomrule
\end{tabular}
\end{table}

\begin{table}[ht]
\centering\scriptsize
\setlength{\tabcolsep}{3.4pt}
\caption{Final success (\%) per domain after 500k steps, averaged over five tasks with five seeds each; the last column is the aggregate of Figure~\ref{fig:online}.
Abbreviations: am, antmaze; hm, humanoidmaze; cube-2/3/4, cube-double/triple/quadruple; puz-3/4, puzzle-$3{\times}3$/$4{\times}4$.}
\label{tab:domainscores}

\begin{tabular}{lccccccccccc}
\toprule
Method & am-giant & am-large & hm-med. & hm-large & cube-2 & cube-3 & cube-4 & puz-3 & puz-4 & scene & Agg.\\
\midrule
SFEdit & 95.9 & 94.7 & 85.3 & 74.6 & 100.0 & 67.4 & 79.8 & 100.0 & 80.0 & 98.5 & 87.6\\
\SFEditqam{} & 95.4 & 97.2 & 86.2 & 61.0 & 99.8 & 70.6 & 79.8 & 100.0 & 64.0 & 98.4 & 85.2\\
QAM-E & 90.9 & 98.6 & 64.6 & 51.0 & 100.0 & 75.2 & 79.5 & 100.0 & 80.0 & 98.1 & 83.8\\
iQAM & 55.6 & 97.9 & 90.7 & 62.0 & 99.9 & 74.2 & 71.5 & 100.0 & 64.0 & 99.0 & 81.5\\
QAM & 53.9 & 97.4 & 87.1 & 74.1 & 99.8 & 76.1 & 59.8 & 100.0 & 59.9 & 98.6 & 80.7\\
TRQAM & 71.0 & 98.5 & 86.6 & 45.8 & 100.0 & 76.9 & 77.0 & 100.0 & 42.2 & 99.1 & 79.7\\
EXPO & 87.0 & 81.4 & 74.2 & 50.7 & 99.0 & 52.6 & 78.9 & 100.0 & 39.4 & 99.2 & 76.2\\
FQL & 82.3 & 24.2 & 77.3 & 60.5 & 99.7 & 48.5 & 79.0 & 100.0 & 56.0 & 99.2 & 72.7\\
RLPD & 85.9 & 97.2 & 61.7 & 0.0 & 72.1 & 4.1 & 75.0 & 99.9 & 100.0 & 89.9 & 68.6\\
DSRL & 21.7 & 82.0 & 76.3 & 34.8 & 98.3 & 2.2 & 67.1 & 100.0 & 40.0 & 98.7 & 62.1\\
IFQL & 15.8 & 63.3 & 49.2 & 7.8 & 72.3 & 5.3 & 12.9 & 100.0 & 44.9 & 98.3 & 47.0\\
BAM & 0.6 & 68.4 & 10.6 & 35.3 & 96.9 & 29.8 & 10.7 & 85.2 & 16.1 & 81.9 & 43.5\\
QSM & 65.4 & 18.7 & 83.3 & 0.0 & 0.0 & 0.1 & 0.0 & 0.0 & 0.0 & 1.4 & 16.9\\
\bottomrule
\end{tabular}
\end{table}

\subsection{Baselines}
\label{app:baselines}
\label{app:sources}
\label{app:baselinehparams}
All baselines start from the same checkpoints and follow the protocol above.
QAM, BAM, IFQL, RLPD, FQL, DSRL, and TRQAM run the code of the QAM repository \citep{li2026qam}, EXPO that of its authors \citep{dong2026expo}, and QSM is re-implemented for flow policies \citep{psenka2024qsm}.
FQL, DSRL, and EXPO use their published per-domain settings, and the tilt-based baselines use $\beta=3$.
QAM's protocol uses $\beta=1$ and $\beta=30$ in cube-quadruple and puzzle-$4{\times}4$, respectively, so QAM may be below its tuned setting there; its released runs reach 71.0\% in cube-quadruple.
QAM-E ports the edit branch of the QAM code to our code base with the released edit scales (0.1 in cube-double and scene, where the release turns the edit off); its edit network is trained from the first online step.

\Needspace*{4\baselineskip}
\subsection{Computational cost}
\label{app:compute}
Per update, SFEdit makes $2M$ critic-gradient evaluations and adds no network.
An update takes 1--8\% longer than a QAM update and 2--5\% less than a QAM-E update; an environment step, including action selection, takes 1--9\% longer than with QAM (Table~\ref{tab:compute}).
SFEdit selects actions with a numerically identical implementation that unrolls the $M$ solver steps and skips the critic evaluation that best-of-1 selection in the original QAM code does not need; QAM and QAM-E run as released.

\begin{table}[ht]
\centering\footnotesize
\setlength{\tabcolsep}{4pt}
\caption{\textbf{Wall-clock cost} (ms) per gradient update, per executed action chunk, and per environment step for antmaze-giant / cube-triple / puzzle-$4{\times}4$. An environment step includes one update, simulation, and one action chunk every $H$ steps.}
\label{tab:compute}
\resizebox{\linewidth}{!}{%
\begin{tabular}{@{}lccccc@{}}
\toprule
 & critic $\nabla_a$ per update & extra per action chunk & update (ms) & action chunk (ms) & env.\ step (ms)\\
\midrule
QAM & 1 & -- & 4.15 / 5.06 / 4.97 & 0.34 / 0.38 / 0.35 & 4.76 / 5.92 / 6.29\\
QAM-E & 1 (+1, edit network) & edit-network pass & 4.53 / 5.21 / 5.65 & 0.41 / 0.44 / 0.43 & 5.21 / 6.09 / 6.98\\
SFEdit & $2M=8$ & $M=4$ critic $\nabla_a$ & 4.42 / 5.11 / 5.36 & 0.51 / 0.46 / 0.48 & 5.20 / 5.99 / 6.70\\
\bottomrule
\end{tabular}}
\end{table}

\section{Additional experiments}
\label{app:experiments}

\subsection{Ablation arms}
\label{app:mechanism}
\label{app:ablationarms}
\emph{Flow steps} reruns four methods with four instead of ten flow steps.
\emph{Movement scale} multiplies each domain's default $\kappa$ by 0.25, 1, 2, and 4, which gives aggregates of 86.5, 87.6, 80.7, and 71.5.
\emph{QAM+transport} attaches the solver to QAM and differs from \SFEditqam{} only in the critic target; \emph{RLPD+transport} attaches it to RLPD.
\emph{No transport} keeps the envelope target of \SFEditqam{} but acts and bootstraps at unedited actions; in antmaze-giant it scores 38.2, against 95.4 for \SFEditqam{} and 53.9 for QAM.
\emph{Random direction} keeps the size of each edit and draws its direction at random.
The single-site variants of Table~\ref{tab:analysis}b edit only the executed or only the bootstrap action.

\Needspace*{4\baselineskip}
\subsection{Solver iterations and how often the edit matters}
\label{app:solversteps}
\label{app:diag}
Table~\ref{tab:solversteps} reports the last solver step $\|y_M-y_{M-1}\|$, which measures how far the solve is from a fixed point; it is large only in puzzle-$4{\times}4$, where more iterations also raise success (Table~\ref{tab:analysis}a).
Table~\ref{tab:diag} reports how often the edit changes which of 32 policy samples is best at the start of online training; this is rare in antmaze-large and the humanoid mazes, where SFEdit and QAM finish within 3 points of each other.

\begin{table}[ht]
\centering\small
\caption{Last solver step $\|y_M-y_{M-1}\|$ in the second half of online training.}
\label{tab:solversteps}
\begin{tabular}{lcccc}
\toprule
$M$ & 1 & 2 & 4 (default) & 8\\
\midrule
antmaze-giant & 0.122 & 0.053 & 0.014 & 0.003\\
puzzle-$4{\times}4$ & 0.54 & 0.43 & 0.32 & 0.29\\
\bottomrule
\end{tabular}
\end{table}

\begin{table}[ht]
\centering\small
\caption{How often the edit changes the best of 32 policy samples
at the start of online training, mean edit size, and final success
difference (SFEdit $-$ QAM).
$\ddagger$ indicates near-saturated final success for both methods.}
\label{tab:diag}
\begin{tabular}{@{}lccc@{}}
\toprule
Domain & best sample changes (\% of states) & mean edit size & SFEdit $-$ QAM\\
\midrule
antmaze-large        & 0.1  & 0.00 & $-2.7$\\
humanoidmaze-large   & 1.3  & 0.08 & $+0.5$\\
humanoidmaze-medium  & 1.4  & 0.05 & $-1.8$\\
scene                & 6.2  & 0.12 & $-0.1^{\ddagger}$\\
cube-triple          & 8.8  & 0.21 & $-8.7$\\
cube-double          & 12.6 & 0.23 & $+0.2^{\ddagger}$\\
antmaze-giant        & 12.7 & 0.23 & $+42.0$\\
cube-quadruple       & 16.9 & 0.21 & $+20.0$\\
puzzle-$3{\times}3$  & 18.0 & 0.34 & $0.0^{\ddagger}$\\
puzzle-$4{\times}4$  & 40.9 & 0.52 & $+20.1$\\
\bottomrule
\end{tabular}
\end{table}

\Needspace*{4\baselineskip}
\subsection{Critic-gradient error}
\label{app:noise}
To every critic gradient used by the actor target and the transport we add $\sigma\|\nabla Q(a)\|\,\xi/\sqrt{d}$, where $a$ is the anchor and $\xi\sim\mathcal N(0,I_d)$ is drawn once per sample and held fixed across solver iterations.
At $\sigma=1$ the error is as large as the gradient; Table~\ref{tab:analysis}c reports the results.

\Needspace*{4\baselineskip}
\subsection{Full offline-to-online pipeline}
\label{app:o2o}
Table~\ref{tab:o2ofull} gives the full pipeline, one million offline updates followed by 500k online steps, for our runs and for the results released with QAM \citep{li2026qam}.
It covers seven of the ten domains; in antmaze-large, puzzle-$3{\times}3$, and scene, both released methods already finish at 96\% or more.
Averaged over these seven domains, SFEdit ends the offline phase with the lowest success of our three methods (21.3, against 24.0 for QAM and 24.4 for QAM-E) and the online phase with the highest (86.4, against 71.9 and 79.7, and 78.7 for the released QAM-E).

\begin{table}[ht]
\centering\small
\caption{Full offline-to-online pipeline: success (\%) after one million offline updates $\rightarrow$ after 500k online steps. Released: results released with QAM (12 seeds, per-domain temperatures). Ours: our code base, $\beta=3$. $^\dagger$Released runs use a different setting: discount 0.995 in humanoidmaze-large and 0.99 in cube-triple, and a sparse reward in puzzle-$4{\times}4$.}
\label{tab:o2ofull}
\begin{tabular}{@{}lccccc@{}}
\toprule
 & \multicolumn{2}{c}{Released} & \multicolumn{3}{c}{Ours}\\
\cmidrule(lr){2-3}\cmidrule(lr){4-6}
Domain & QAM & QAM-E & QAM & QAM-E & SFEdit\\
\midrule
antmaze-giant & $18.1\to53.0$ & $1.2\to94.8$ & $4.8\to55.6$ & $1.2\to96.4$ & $0.0\to96.3$\\
humanoidmaze-medium & $66.8\to83.0$ & $58.6\to82.7$ & $66.2\to84.0$ & $62.4\to85.1$ & $65.3\to90.3$\\
humanoidmaze-large$^\dagger$ & $11.3\to20.5$ & $2.1\to16.4$ & $2.4\to54.0$ & $1.5\to29.1$ & $0.9\to64.9$\\
cube-double & $64.2\to99.7$ & $65.0\to99.8$ & $64.4\to99.8$ & $65.0\to100.0$ & $40.7\to99.7$\\
cube-triple$^\dagger$ & $3.4\to70.3$ & $4.5\to79.2$ & $5.3\to77.3$ & $5.9\to68.4$ & $5.3\to73.9$\\
cube-quadruple & $2.7\to71.0$ & $6.5\to79.2$ & $14.0\to59.6$ & $0.0\to78.8$ & $4.1\to80.0$\\
puzzle-$4{\times}4^\dagger$ & $0.2\to3.5$ & $39.1\to98.9$ & $11.2\to73.2$ & $34.5\to100.0$ & $32.7\to100.0$\\
\bottomrule
\end{tabular}
\end{table}

\section{Real-robot setup}
\label{app:realprotocol}
\label{app:realbaselines}

\paragraph{Hardware and tasks.}
A Franka Research~3 arm carries a Robotiq 2F-85 gripper, a wrist-mounted Intel RealSense D405, and an external D435.
Actions are end-effector pose targets and a binary gripper command at 10~Hz; the policy outputs ten-step chunks, of which eight steps are executed.
Episodes end after 200 steps for Screw Sorting and 250 for Plate Stacking.
A single RTX 5060 Ti GPU runs the frozen $\pi_{0.5}$ and the online learners.

\paragraph{Policies.}
The teacher is $\pi_{0.5}$ \citep{black2025pi05} fine-tuned on 100 teleoperated demonstrations and then frozen.
The student is a flow with 8.63M parameters, about $1/50$ of the action expert of $\pi_{0.5}$; it reads the teacher's frozen representation and proprioception and is distilled from teacher samples by flow matching.

\paragraph{Online learning.}
All methods share the reward ($-1$ per chunk and 0 on success, judged by an operator), the replay buffer of online data only, the critic, the workspace checks, and 5{,}000 warm-up steps; during warm-up SFEdit executes unedited student samples, so its edit gives it no head start; training times, including the 45-minute budget, count from the end of warm-up.
DSRL acts in the teacher's noise space, RLT conditions an actor on the teacher's action chunk \citep{xu2026rltoken}, and QAM uses the student and critic of SFEdit without the envelope target, the transport, and iQAM.
The robot values $\kappa=0.05$ and $\beta=0.3$ were fixed before the reported runs (Table~\ref{tab:realhparams}).

\paragraph{Evaluation.}
Each final policy is evaluated on 30 episodes with randomized object positions.
After 10 minutes of training, SFEdit already leads on Screw Sorting with 54.4\%, against 44.4\% for QAM, 35.6\% for RLT, and 27.8\% for DSRL.

\begin{table*}[t]
\centering\footnotesize
\setlength{\tabcolsep}{4pt}
\renewcommand{\arraystretch}{1.15}
\caption{Real-robot online learning configurations.}
\label{tab:realhparams}

\begin{tabularx}{\textwidth}{
@{}
>{\raggedright\arraybackslash}p{0.13\textwidth}
*{4}{>{\raggedright\arraybackslash}X}
@{}
}
\toprule
 & SFEdit & QAM & DSRL & RLT\\
\midrule

Policy
& Flow student
& Flow student
& SAC actor on teacher noise
& Teacher-chunk-conditioned actor\\

State
& Teacher features + proprioception
& Teacher features + proprioception
& Prefix features + proprioception
& Same as DSRL\\

Actor
& 8.63M; Adam $3\times10^{-5}$
  \newline Clip 1.0; batch 64
& 8.63M; Adam $3\times10^{-5}$
  \newline Clip 1.0; batch 64
& MLP $1024\times3$; 4.27M
  \newline LR $10^{-4}$
& MLP $1024\times3$; 4.35M
  \newline LR $10^{-4}$; noise std 0.02\\

Critic LR
& $3\times10^{-4}$
& $3\times10^{-4}$
& $3\times10^{-4}$
& $3\times10^{-4}$\\

Objective
& $\Lfm+0.3\Lam$
  \newline Envelope target
& $\Lfm+0.3\Lam$
  \newline Standard target
& SAC; target entropy 0
& BC weight 25\\

Method settings
& iQAM; proximal transport
  \newline $\kappa=0.05$, $\beta=0.3$
  \newline $M=4$, $\rho=1/2$
& Standard QAM
  \newline No proximal transport or iQAM
& Temperature LR $3\times10^{-4}$
& Reference dropout 0.5
  \newline Anchor radius 0.5
  \newline 2 critic updates / actor update\\

Reference
& Fixed distilled student
& Fixed distilled student
& --
& --\\

Update-to-data
& 10 & 10 & 10 & 10\\

Warm-up steps
& 5,000 & 5,000 & 5,000 & 5,000\\

\bottomrule
\end{tabularx}
\end{table*}